\documentclass[lettersize,journal]{IEEEtran}
\usepackage{amsmath,amsfonts}
\usepackage{algorithmic}
\usepackage{algorithm}
\usepackage{array}
\usepackage[caption=false,font=normalsize,labelfont=sf,textfont=sf]{subfig}
\usepackage{textcomp}
\usepackage{stfloats}
\usepackage{url}
\usepackage{verbatim}
\usepackage{graphicx}
\usepackage{cite}
\usepackage{etoc} 
\usepackage{ulem}
\usepackage{url}

\usepackage{scalerel}
\usepackage{color}
\usepackage{tikz}
\usetikzlibrary{svg.path}
\definecolor{orcidlogocol}{HTML}{A6CE39}
\tikzset{
  orcidlogo/.pic={
    \fill[orcidlogocol] svg{M256,128c0,70.7-57.3,128-128,128C57.3,256,0,198.7,0,128C0,57.3,57.3,0,128,0C198.7,0,256,57.3,256,128z};
    \fill[white] svg{M86.3,186.2H70.9V79.1h15.4v48.4V186.2z}
                 svg{M108.9,79.1h41.6c39.6,0,57,28.3,57,53.6c0,27.5-21.5,53.6-56.8,53.6h-41.8V79.1z M124.3,172.4h24.5c34.9,0,42.9-26.5,42.9-39.7c0-21.5-13.7-39.7-43.7-39.7h-23.7V172.4z}
                 svg{M88.7,56.8c0,5.5-4.5,10.1-10.1,10.1c-5.6,0-10.1-4.6-10.1-10.1c0-5.6,4.5-10.1,10.1-10.1C84.2,46.7,88.7,51.3,88.7,56.8z};
  }
}
\newcommand\orcidicon[1]{\href{https://orcid.org/#1}{\mbox{\scalerel*{
\begin{tikzpicture}[yscale=-1,transform shape]
\pic{orcidlogo};
\end{tikzpicture}
}{|}}}}
\usepackage{hyperref}
\hypersetup{
    colorlinks=true,
    linkcolor=blue,
    filecolor=black,      
    urlcolor=magenta,
    citecolor=purple
}
\usepackage{xcolor}
\usepackage{ulem}
\usepackage{multirow}
\usepackage{colortbl}
\usepackage{makecell,booktabs}
\usepackage{amssymb}
\usepackage[pagewise]{lineno}
\usepackage[table]{xcolor}
\newcommand\eg{\textit{e.g.}}

\newcommand{\settablefont}{\fontsize{7.3}{12.5}\selectfont}

\usepackage{xspace}
\usepackage{pifont}

\usepackage{etoolbox}
\usepackage{adjustbox}
\usepackage{capt-of}
\usepackage{needspace}
\usepackage{placeins}
\usepackage{longtable}
\usepackage{tabularx}

\DeclareRobustCommand{\ourmethod}{{\fontfamily{lmtt}\fontseries{b}\selectfont MulGeCa}\xspace}
\newcommand{\clgray}[1]{{\color{gray}#1}}
\definecolor{resultpurple}{HTML}{F5EDFC}
\definecolor{darkgrey}{RGB}{120,120,120}
\definecolor{mygrey}{RGB}{200,200,200}

\title{\ourmethod: Anchoring Scattered Semantic Representations \\to Physical Entities}

\author{
Sicen Guo$^{\orcidicon{0009-0000-8079-8056}\,}$,
Han Luo$^{\orcidicon{0009-0003-4338-3363}\,}$,
Yukki Hong$^{\orcidicon{0009-0001-0800-4343}\,}$,
Jiahang Li$^{\orcidicon{0009-0005-8379-249X}\,}$,
Ruiheng Wang$^{\orcidicon{0009-0003-3711-4458}\,}$,
Jin Wu$^{\orcidicon{0000-0001-5930-4170}\,}$,\\
Wei Ye$^{\orcidicon{0000-0002-3784-7788}\,}$,
Hanli Wang$^{\orcidicon{0000-0002-9999-4871}\,}$,~\IEEEmembership{Senior Member,~IEEE},
Rui Fan$^{\orcidicon{0000-0003-2593-6596}\,}$,~\IEEEmembership{Senior Member,~IEEE}%
\thanks{
\emph{Sicen Guo and Han Luo are co-first authors.}}%
\thanks{
\emph{Corresponding author: Rui Fan.}}%
\thanks{Sicen Guo, Han Luo, Yukki Hong and Ruiheng Wang are with the College of Electronic \& Information Engineering, Tongji University, Shanghai 201804, China (e-mail: guosicen, luohantju, hongyvqi, 2450352@tongji.edu.cn).}%
\thanks{Jiahang Li is with Peking University, Beijing, China (e-mail: jiahangli25@stu.pku.edu.cn).}%
\thanks{Jin Wu is with School of Artificial Intelligence, University of Science and Technology Beijing, Beijing, China (e-mail: wujin@ustb.edu.cn).}%
\thanks{Wei Ye is with the College of Electronics and Information Engineering, Tongji University, Shanghai 201804, China. He is also with the Shanghai Innovation Institute, Shanghai 200231, China (e-mail: yew@tongji.edu.cn).}%
\thanks{Hanli Wang is with the College of Electronic and Information Engineering, the School of Computer Science and Technology, and the Key Laboratory of Embedded System and Service Computing (Ministry of Education), Tongji University, Shanghai 201804, China (e-mail: hanliwang@tongji.edu.cn).}%
\thanks{Rui Fan is with the College of Electronic and Information Engineering, Shanghai Institute of Intelligent Science and Technology, Shanghai Research Institute for Intelligent Autonomous Systems, Shanghai Key Laboratory of Intelligent Autonomous Systems, State Key Laboratory of Autonomous Intelligent Unmanned Systems, and Frontiers Science Center for Intelligent Autonomous Systems (Ministry of Education), Tongji University, Shanghai 201804, China (e-mail: rui.fan@ieee.org).
}%
}

\begin{document}


\makeatletter
\let\mulgecasuppTitle\@maketitle
\makeatother

\maketitle
\normalem

\begin{abstract}
Recent open-vocabulary segmentation methods leverage pretrained vision-language models (VLMs) to recognize arbitrary text queries beyond the constraints of closed-set categories. Despite their promise, adapting image-level vision-language representations to dense pixel-level prediction remains fundamentally challenging. Semantic representations from VLMs are often scattered and weakly structured, making it difficult to bind open-vocabulary concepts to their corresponding physical entities. To solve this problem, our key insight is that category-agnostic depth cues provide spatial constraints that can bind semantic responses to depth-consistent physical support. To this end, we propose \ourmethod, which leverages estimated relative depth to hierarchically calibrate scattered VLM semantics at the scene, region, and instance levels. Specifically, \ourmethod incorporates a global-geometry text embedding calibrator to inject dynamic geometric context into text prompts, a geometric-contextual anchor aggregator to modulate attention mechanisms with geometric-consistency biases, and a centroid-purified mask refiner to suppress boundary noise via centripetal weighted aggregation. Extensive experiments on challenging benchmarks demonstrate that \ourmethod improves the Base MAFT+ baseline on all five benchmarks, with particular improvements in cluttered scenarios. Notably, our method exhibits strong robustness in complex scenes, providing an effective pathway for anchoring scattered semantic representations to depth-consistent regions.
\end{abstract}


\section{Introduction}
\label{sec:intro}

\begin{figure}[t!]
\centering
\includegraphics[width=\linewidth]{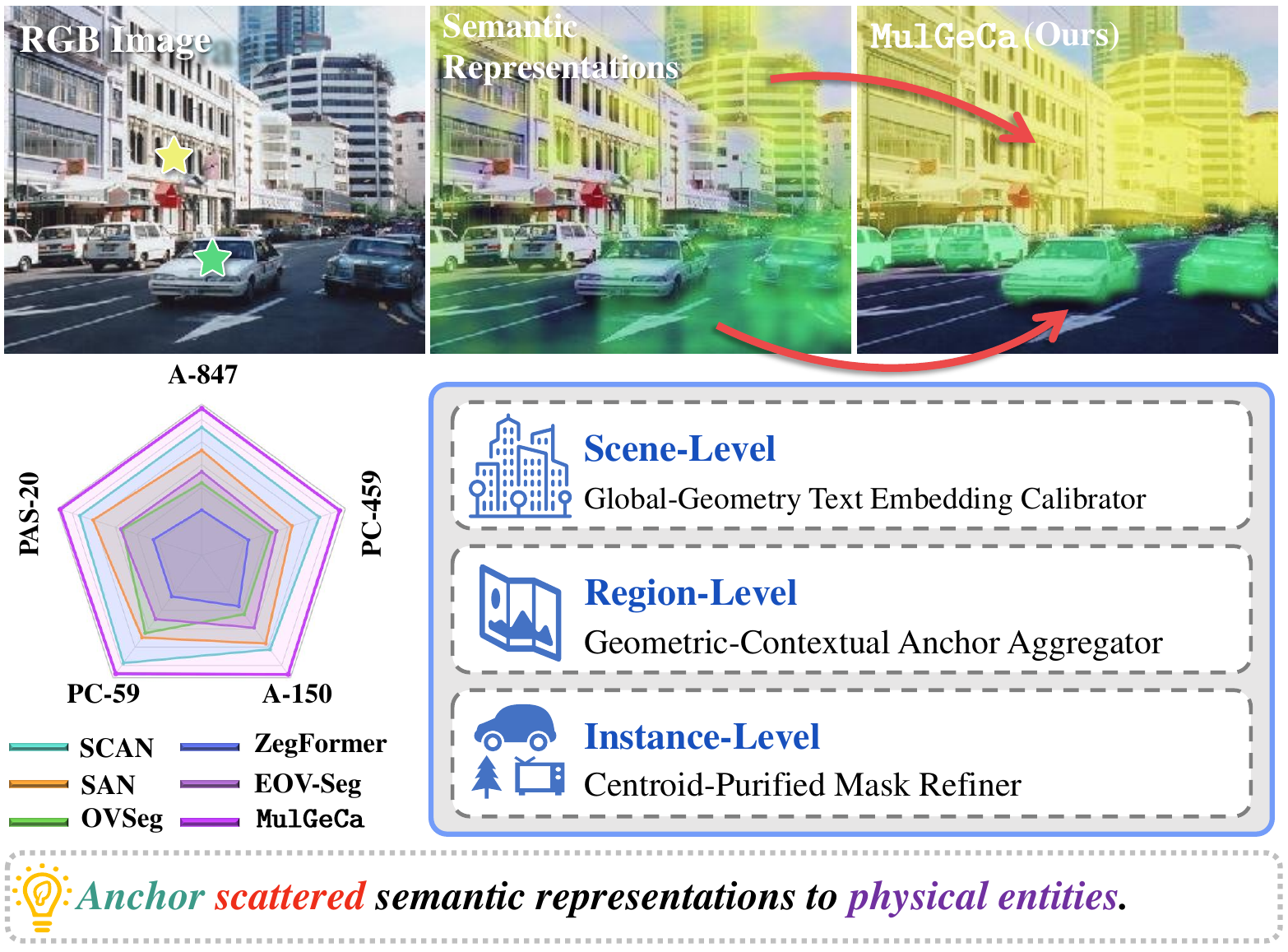}
\centering
\caption{Overview, motivation, and performance comparison of \ourmethod.}
    \label{fig:page1}
\end{figure} 

Open-vocabulary segmentation (OVS) aims to recognize and segment arbitrary objects beyond the constraints of closed-set categories \cite{shao2026excluding, liang2023open, xu2023learning, shin2024towards}.
Vision-language models, or VLMs, such as the contrastive language-image pre-training model CLIP \cite{radford2021learning} and the large-scale image and noisy-text embedding model ALIGN \cite{jia2021scaling}, have significantly advanced this field through large-scale image–text pretraining. 
Consequently, current OVS research \cite{xu2023side, jiang2024open,zhu2024clip} primarily focuses on how to leverage the remarkable zero-shot generalizability of VLMs for dense pixel-level prediction \cite{zhou2022extract,jiao2023learning,yang2026segcoi}. 

Despite its promise, adapting VLMs to dense pixel-level prediction introduces a fundamental representational bottleneck. 
Semantic features from the VLM tend to be scattered and unstructured across the entire image, hindering precise localization \cite{vivanco2023geoclip}.
This issue arises primarily from the image-level contrastive supervision used during VLM training, where the vision encoder captures global aligned context rather than local pixel-level details \cite{yu2023zero,jiang2023clip}.
To alleviate these issues, recent works \cite{yu2023convolutions, jiao2024collaborative, ding2022decoupling,li2025mask, wang2024xmask3d} introduce mask-proposal pipelines to reformulate the OVS task as region-level classification and matching. However, despite architectural advancements, efforts to bind semantic representations to physical entities have yet to yield significant results \cite{chng2026aligning, gao2025prformer, das2024mta}. 
A common manifestation of this problem is the ``Bag-of-Words'' \cite{zhang2010understanding, yuksekgonul2022and, koishigarina2025clip} behavior: while the model can reliably detect high-level concepts, \eg, ``red'' or ``car'', it struggles to bind these semantic representations to the corresponding physical entities. This issue becomes especially problematic in cluttered scenes with ambiguous boundaries or severe occlusions, further leading to classification hallucinations \cite{bai2024hallucination,liu2024investigating}.
Additionally, directly fine‑tuning the model to enforce such connections risks overfitting and catastrophic forgetting of the model's zero-shot generalizability \cite{zhai2024investigating, luo2025empirical}.

In this paper, we revisit this problem from a fundamentally different perspective: semantic concepts are not free-floating visual symbols, but should be anchored to physical entities with stable geometric support. In the physical world, objects typically exhibit surface continuity within their extent and geometric discontinuities at boundaries, which are largely independent of categories, textures, and colors \cite{xu2026occlusion}. These properties make geometric priors a natural scaffold for anchoring open-vocabulary semantics \cite{xiao2017robust, hou20193d}.

For image-based OVS, an effective geometric prior should capture physical structure while remaining compatible with dense 2D prediction. Among different geometric representations, depth maps provide a particularly suitable interface: they encode dense, pixel-aligned cues such as surface continuity and occlusion boundaries, while remaining directly compatible with masks, feature maps, and visual encoders \cite{chen2025leveraging}. Therefore, depth offers a simple yet effective geometric prior for anchoring semantic representations to physical entities.

Despite this potential, integrating geometric priors into OVS remains largely unexplored, mainly due to the severe modality gap \cite{peng2023openscene}.
In contrast to high-dimensional and abstract semantic features \cite{vesdapunt2024hvclip}, geometric priors provide explicit but low-dimensional geometric constraints \cite{li2024geodc}.
Consequently, indiscriminate concatenation or addition of geometric and contextual features is not only suboptimal for cross-modal alignment \cite{guo2026fully}, but also disrupts the pre-trained semantic distribution, thereby compromising its zero-shot generalizability.

In light of this, we propose \ourmethod, a \underline{\textbf{Mul}ti-level \textbf{Ge}ometric \textbf{Ca}libration} framework. We hierarchically reconstruct the model's geometric awareness at three levels:
\ding{182} \textbf{Scene-level}: We introduce the global-geometry text embedding calibrator (G$^2$TEC). By injecting dynamic global geometric contexts into static prompts, it generates conditioned text embeddings with enhanced global scene perception.
\ding{183} \textbf{Region-level}: We design the geometric-contextual anchor aggregator (GCA$^2$), which leverages a frozen vision foundation model (VFM), a geometric-consistency bias generator, and a feature interactor to enhance geometric consistency and locally aggregate geometric-contextual anchors.
\ding{184} \textbf{Instance-level}: We present the centroid-purified mask refiner (CPMR), which replaces conventional equal‑weight mask pooling with a geometric‑guided centripetal weighted aggregation to suppress edge noise, thereby refining the mask queries. 

In summary, we reveal the problem of ``semantics anchoring failure'' in current OVS models and propose \ourmethod, a geometry-aware framework that anchors semantic representations to physical entities at the scene, region, and instance levels, as illustrated in Fig. \ref{fig:page1}. Extensive experiments across multiple challenging OVS benchmarks \cite{zhou2019semantic, mottaghi2014role, everingham2010pascal} demonstrate superior performance, with particular gains in complex occlusion and cluttered scenarios.
We hope our study will inspire future research on anchoring semantic representations to physical entities for open-vocabulary segmentation.

\section{Related Work}
\label{sec:related_work}

\subsection{Open-Vocabulary Segmentation}
\label{sec:ovss}

Existing OVS methods \cite{10684834, wysoczanska2024clipdinoiser, lan2024proxyclip, hajimiri2025naclip} can be broadly grouped into two categories: per-pixel dense matching and mask classification. Per-pixel methods, such as CAT-Seg \cite{cho2024cat} and SED \cite{xie2024sed}, construct dense image-text or cost volumes and refine them via aggregation and decoding. In contrast, mask-classification approaches \cite{liang2023open, xu2023side, han2023open} first generate class-agnostic region proposals and then perform region–text alignment. 
Dense correspondence-based methods \cite{cho2024cat, xie2024sed} facilitate global similarity modeling and long-range interactions, yet typically introduce greater computational and architectural complexity. 
In contrast, mask-classification methods are more compatible with CLIP-based region--text alignment, but remain sensitive to the distribution gap between masked region features and CLIP's global image representations \cite{jiao2023learning, li2025mask}.
To alleviate this gap, we propose a novel framework that integrates geometric priors to anchor scattered semantic representations to physical entities.

\subsection{Prompt Learning}
\label{sec:prompt}

To efficiently adapt pre-trained VLMs to downstream tasks, prompt learning has emerged as a more efficient alternative to full fine-tuning. Early static prompt learning methods, such as CoOp \cite{Zhou_2022} and VPT \cite{jia2022visual}, learn task-specific prompt tokens, enabling lightweight adaptation without updating the entire model. Subsequently, CoCoOp \cite{zhou2022conditional} introduces conditional prompt learning, generating instance-specific prompts conditioned on global image features. More recently, these dynamic prompting strategies have been extended to dense prediction tasks \cite{zhu2023segprompt,liu2022prompt,zhao2025dpseg}, further guiding segmentation decoders through instance-aware dual-prompting mechanisms.
Despite the efficacy of dynamic prompting, existing methods primarily rely on 2D appearance cues, which often fail to capture accurate physical boundaries in complex scenarios with severe occlusions or color ambiguities \cite{bai2024hallucination, liu2024investigating}.
To bridge this gap, we incorporate scene-level geometric priors into text embedding generation, enabling physically consistent context aggregation.

\section{Methodology}
\label{sec:method}

\subsection{Overall Workflow}

\begin{figure*}[t!]
\centering
\includegraphics[width=\textwidth]{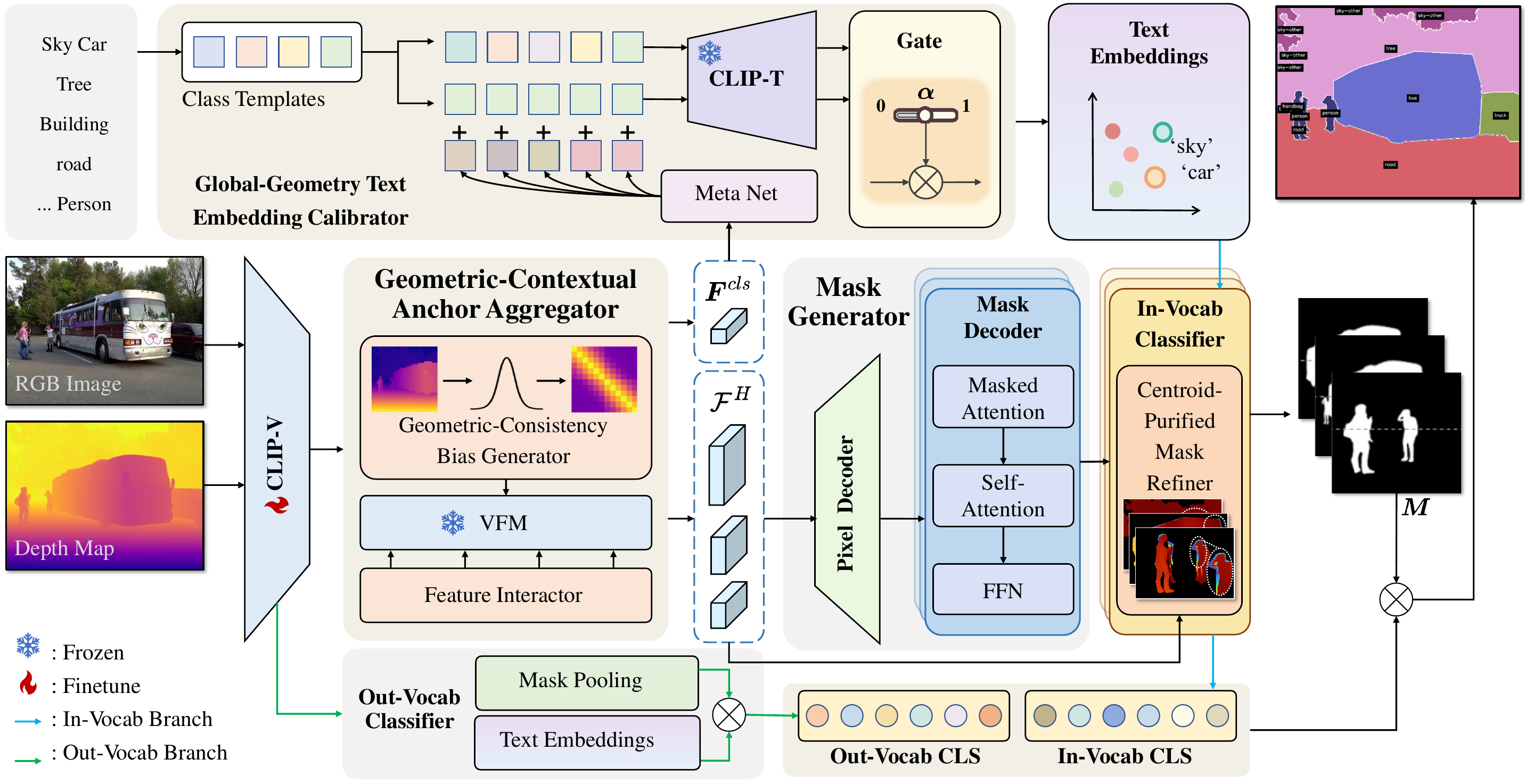}
\centering
\caption{An illustration of our proposed \ourmethod. Given an RGB image, a depth map, and class labels, \ourmethod extracts and aggregates semantic features through vision-text interaction, grounding them in real-world physical entities.}
\label{fig:framework}
\end{figure*}

To anchor scattered semantic representations to physical entities, we propose \ourmethod, a multi-level geometric calibration framework. As illustrated in Fig. \ref{fig:framework}, our framework adopts a dual-branch design to bridge the modality gap across three levels. The vision branch comprises a CLIP-based vision encoder (CLIP-V), a GCA$^2$ module, and a mask generator. The text branch includes a G$^2$TEC module, along with in-vocabulary and out-of-vocabulary classifiers. 

First, the RGB image $\boldsymbol{I}^R \in \mathbb{R}^{3 \times H \times W}$ and the corresponding depth map $\boldsymbol{I}^D \in \mathbb{R}^{H \times W}$ are processed by a pre-trained CLIP-V to generate a hierarchical feature pyramid $\mathcal{F}^{C}$. Subsequently, the GCA$^2$ module is employed to aggregate a $C$-dimensional \texttt{<CLS>} feature $\boldsymbol{F}^{cls}$ and a heterogeneous feature pyramid $\mathcal{F}^H$. These multi-scale features are then fed into a mask generator based on Mask2Former \cite{cheng2022masked} to generate class-agnostic mask proposals $\boldsymbol{M}$.
In parallel, a set of class names $\mathcal{C}=\left\{c_1, \ldots, c_K\right\}$ is mapped to natural language prompts $\boldsymbol{P}=\left\{ \boldsymbol{P}_1, \ldots, \boldsymbol{P}_K \right\}$ and encoded into text embeddings $\tilde{\boldsymbol{T}}$ via the G$^2$TEC module, where $K$ denotes the number of classes. 
Once mask proposals are obtained, they are categorized with text embeddings $\tilde{\boldsymbol{T}}$ in a contrastive manner via the in-vocabulary classifier. Specifically, the conventional equal-weight mask pooling module is replaced by the CPMR module to suppress boundary noise. During inference, the out-vocab classifier performs mask pooling on CLIP-V features directly to derive object embeddings, enabling generalization to unseen classes. Ultimately, we aggregate the classification scores from both the in-vocab and out-vocab classifiers, and integrate them with mask proposals $\boldsymbol{M}$ to generate the final segmentation result.

The G$^2$TEC, GCA$^2$, and CPMR modules enforce geometric consistency while preserving the open-vocabulary generalizability. In the following sections, we detail each module and describe how they cooperate to enable robust geometry-aware representation learning.

 \subsection{Global-Geometry Text Embedding Calibrator}
\label{sec:scene_prompt}

Standard VLMs typically rely on static, predefined templates that treat semantic concepts as abstract visual symbols, overlooking the concrete physical layout of the scene \cite{radford2021learning, yuksekgonul2022and}. Although several prompt learning techniques \cite{zhou2022conditional} aim to generate instance-specific context, they rely solely on 2D RGB cues. In cluttered scenes, these methods tend to misinterpret local semantic features as independent objects, thereby generating misleading contextual information. To address this issue, the G$^2$TEC module injects scene-level geometric priors into the textual semantic space, producing text embeddings conditioned on the current geometric scene rather than fixed prompts or RGB-only cues.

First, we extract the \texttt{<CLS>} feature $\boldsymbol{F}^{cls} \in \mathbb{R}^{C \times \frac{H}{32} \times \frac{W}{32}}$ from the GCA$^2$ module and further generate a global geometric prior $\boldsymbol{G} \in \mathbb{R}^{C}$.
In the text branch, each class label $c_i \in \mathcal{C}$ is prompted with $n$ natural-language templates, forming the prompt token set $\boldsymbol{P}_i = \left\{\boldsymbol{p}_{i,1}, \ldots, \boldsymbol{p}_{i,n}\right\}$. Subsequently, we dynamically calibrate the text prompts by defining a learnable context based on static prompts $\boldsymbol{P}$. 
We employ a lightweight meta-Net $\mathcal{M}(\cdot)$ to map $\boldsymbol{G}$ into a scene-specific prompt shift $\Delta\mathcal{P} = \mathcal{M}(\boldsymbol{G})$, yielding dynamic prompt token $\mathcal{P} = \mathcal{P}_0 + \Delta\mathcal{P}$. 
For each class label $c_i$, we construct the $k$-th prompt sequence $\boldsymbol{s}_{i,k}$ by concatenating the prompt token $\boldsymbol{p}_{i,k}$ with the class name embedding $\boldsymbol{e}_i$, bounded by start-of-sequence (\texttt{SOS}) and end-of-sequence (\texttt{EOS}) tokens. 
These sequences are then encoded by the CLIP Text Encoder (CLIP-T) to obtain dynamic text embeddings $\boldsymbol{t}_{i,k} \in \mathbb{R}^C$ as follows:
\begin{equation}
    \boldsymbol{t}_{i,k} = \operatorname{CLIP-T}\left( \left[ \boldsymbol{e}_{\texttt{SOS}}, \boldsymbol{p}_{i,k}, \boldsymbol{e}_i, \boldsymbol{e}_{\texttt{EOS}} \right] \right).
\end{equation}

Directly replacing the original text embeddings with $\boldsymbol{t}_{i,k}$ may disrupt CLIP's pre-aligned semantic space, leading to catastrophic forgetting and degraded zero-shot generalizability \cite{jia2022visual, zhou2022conditional}. To mitigate this issue, we introduce a gating mechanism that adaptively fuses the dynamic geometric context with the original text embeddings. Let $\boldsymbol{t}_{i,k}^0$ denote the static semantic text embeddings for class $c_i$, derived from standard prompt templates, \eg, \textit{``a photo of a \{$c_i$\}''}. The calibrated text embedding $\tilde{\boldsymbol{t}}_{i,k}$ is computed via an adaptive gating mechanism:
\begin{equation}
    \tilde{\boldsymbol{t}}_{i,k} = \operatorname{Norm} \Big( (1 - \boldsymbol{\alpha}) \odot \boldsymbol{t}_{i,k}^0 + \boldsymbol{\alpha} \odot \boldsymbol{t}_{i,k} \Big),
\end{equation}
where $\boldsymbol{j} \in \mathbb{R}^C$ is a learnable channel-wise gating vector, $\boldsymbol{\alpha} = \operatorname{Sigmoid}(\boldsymbol{j}) \in \mathbb{R}^C$ gives the per-channel fusion weights in the range $(0,1)$. $\operatorname{Sigmoid}(\cdot)$ denotes the Sigmoid function, $\odot$ is element-wise multiplication, and $\mathrm{Norm}(\cdot)$ denotes a normalization operation.
After appending the void class, $\tilde{\boldsymbol{T}}$ is expanded to $\mathbb{R}^{(N+1) \times C}$ for downstream dense matching, where $N$ is the total number of prompts across all classes.

\subsection{Geometric-Contextual Anchor Aggregator}
\label{sec:region}
While G$^2$TEC improves scene-level perception through global geometric priors, region-level visual modeling remains limited without explicit geometric constraints \cite{wang2024open, tao2026geoguide}.
Such a limitation often results in feature bleeding \cite{saxena2025gen, khosla2025relocate} or semantic leakage \cite{chen2026semantic, gonen2025does} across occlusion boundaries and between visually similar yet distinct objects. To tackle these challenges, we introduce the GCA$^2$ module, which enhances geometric consistency without updating the frozen VFM. Specifically, it first modulates the VFM's self-attention mechanism via geometric-consistency bias and then reinforces geometric constraints through heterogeneous feature interaction. 

\paragraph{\textbf{Geometric-Consistency Bias Generator}}

\begin{figure}[t!]
\centering
\includegraphics[width=0.48\textwidth]{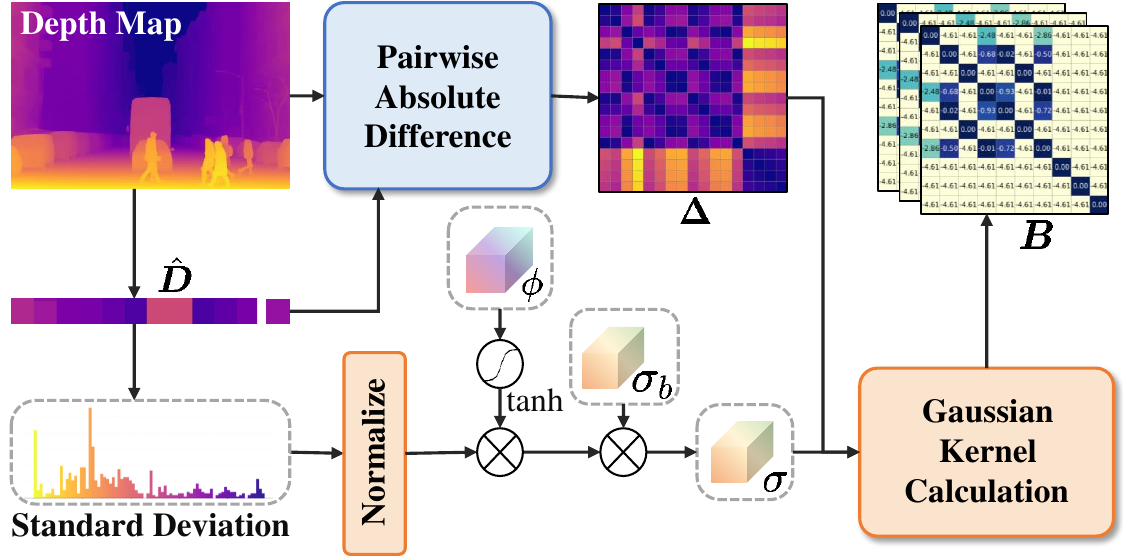}
\centering
\caption{Details of our proposed geometric-consistency bias generator.}
    \label{fig:bias}
\end{figure} 

As shown in Fig. \ref{fig:bias}, to construct geometric-consistency bias, we first flatten the depth map $\boldsymbol{I}^D$ into a depth sequence $\boldsymbol{D}\in \mathbb{R}^{\frac{HW}{16\times16}}$. 
We append a summary token $\boldsymbol{d}$ encoding the mean scene depth to the depth sequence, yielding the augmented geometric sequence $\hat{\boldsymbol{D}} = [\boldsymbol{D}; \boldsymbol{d}] \in \mathbb{R}^{ (\frac{HW}{16 \times 16} + 1)}$.
We further construct a pairwise depth-relation matrix $\boldsymbol{\Delta} \in \mathbb{R}^{\left(\frac{HW}{16\times16}+1\right) \times \left(\frac{HW}{16\times16}+1\right)}$, by measuring absolute depth differences between augmented geometric sequence:
$
\label{eq:gcaa_pairwise}
\Delta_{m,n} = \left| \hat{d}_{m} - \hat{d}_{n} \right|,
$
where $\Delta_{m,n}$ denotes the pairwise depth difference between the $m$-th and $n$-th tokens, and $\hat{d}_{m}$ is the corresponding value of the $m$-th token in $\hat{\boldsymbol{D}}$.
Subsequently, we convert the pairwise depth differences into geometric-consistency bias using a Gaussian kernel. The affinity matrix $\boldsymbol{A}$ and the bias $\boldsymbol{B}$ are computed as:
\begin{equation}
    \boldsymbol{A} = \exp\!\left(-\frac{\Delta^{2}}{2\sigma^{2}}\right),
\end{equation} 
\begin{equation}
    \boldsymbol{B} = \operatorname{clamp}\!\left(\log\big(\operatorname{clamp}(\boldsymbol{A},0.05,1)\big),-8,0\right),
\end{equation}
where $\operatorname{clamp}$ operation bounds $\boldsymbol{A}$ and $\boldsymbol{B}$ within $[0.05,1]$ and $[-8,0]$, respectively, to stabilize the logarithm and prevent the bias from destabilizing or dominating attention. To account for regionally specific geometric variations, we introduce an adjustment to a learnable parameter $\sigma_b$, defining the Gaussian bandwidth $\sigma$ as $\sigma = \sigma_b \cdot (1 + w \cdot \tanh(\phi) \cdot (\operatorname{Norm}(\operatorname{Std}(\hat{\boldsymbol{D}}))-1))$, where learnable parameter $\phi$ modulates the sensitivity to the geometric sequence, and $w$ is a fixed scaling factor.

Formally, let $\boldsymbol{Q},\boldsymbol{K},\boldsymbol{V}\in \mathbb{R}^{n_h \times (\frac{HW}{16^2}+1)\times d_k}$ denote the query, key, and value embeddings in VFM attention layers, where $n_h$ is the number of attention heads and $d_k$ is the per-head feature dimension. We incorporate the geometric-consistency bias $\boldsymbol{B}$ into the self-attention computation $\operatorname{Attn}(\cdot)$ as:
\begin{equation}
    \operatorname{Attn}(\boldsymbol{Q},\boldsymbol{K},\boldsymbol{V})=\operatorname{softmax}\!\left(\frac{\boldsymbol{Q}\boldsymbol{K}^{\top}}{\sqrt{d_k}}+\boldsymbol{B}\right)\boldsymbol{V}.
\end{equation}
As a plug-and-play module, this formulation explicitly injects geometric-consistency constraints into the attention process and can be readily integrated into existing Transformer architectures, thereby improving the robustness of geometric semantic alignment.

\paragraph{\textbf{Heterogeneous Feature Interactor}}
While the geometric-consistency bias constrains VFM attention, its effectiveness is limited when the backbone features lack explicit geometric context. Therefore, we further introduce a heterogeneous feature interactor to inject multi-scale spatial priors into the VFM backbone.
We first flatten and concatenate the hierarchical CLIP feature pyramid $\mathcal{F}^{C}=\{\boldsymbol{F}_{\frac{1}{4}}^C, 
\boldsymbol{F}_{\frac{1}{8}}^C, 
\boldsymbol{F}_{\frac{1}{16}}^C\}$ across scales, forming a unified spatial token sequence 
$\boldsymbol{T}\in\mathbb{R}^{N_H\times C}$, where $N_H=\frac{HW}{4^2}+\frac{HW}{8^2}+\frac{HW}{16^2}$.
In the $i$-th interaction block, we use the VFM token sequence 
$\boldsymbol{F}^{i}_{\operatorname{vfm}}\in\mathbb{R}^{\frac{HW}{16^2}\times C}$ 
as queries and the unified spatial token sequence $\boldsymbol{T}$ as keys and values. The VFM token sequence in the $i$-th interaction block is updated as:
\begin{equation}
\label{eq:hete_mha}
\begin{aligned}
\boldsymbol{F}^{i+1}_{\operatorname{vfm}}
&= \boldsymbol{F}^{i}_{\operatorname{vfm}}
+\boldsymbol{\gamma}^{i}\odot
\operatorname{Attn}\Big(
\operatorname{Norm}\big(\boldsymbol{F}^{i}_{\operatorname{vfm}}\big), \\
&\phantom{= \boldsymbol{F}^{i}_{\operatorname{vfm}}
+\boldsymbol{\gamma}^{i}\odot
\operatorname{Attn}\Big(}
\operatorname{Norm}\big(\boldsymbol{T}\big),
\operatorname{Norm}\big(\boldsymbol{T}\big)
\Big),
\end{aligned}
\end{equation}
where $\boldsymbol{\gamma}^{i}\in\mathbb{R}^{C}$ is a learnable channel-wise scaling vector. The interactor and the bias play complementary roles, jointly enhancing region-level geometric consistency and robustness. Finally, GCA$^2$ fuses the spatial token sequence $\boldsymbol{T}$ with the VFM tokens $\boldsymbol{F}^{i}_{\operatorname{vfm}}$ to produce a \texttt{<CLS>} representation $\boldsymbol{F}^{cls}$ and a heterogeneous feature pyramid $\mathcal{F}^{H}$ for downstream mask generation.

\subsection{Centroid-Purified Mask Refiner}
\label{subsec:instance_level_cpmr}

\begin{figure*}[t!]
\centering
\includegraphics[width=\textwidth]{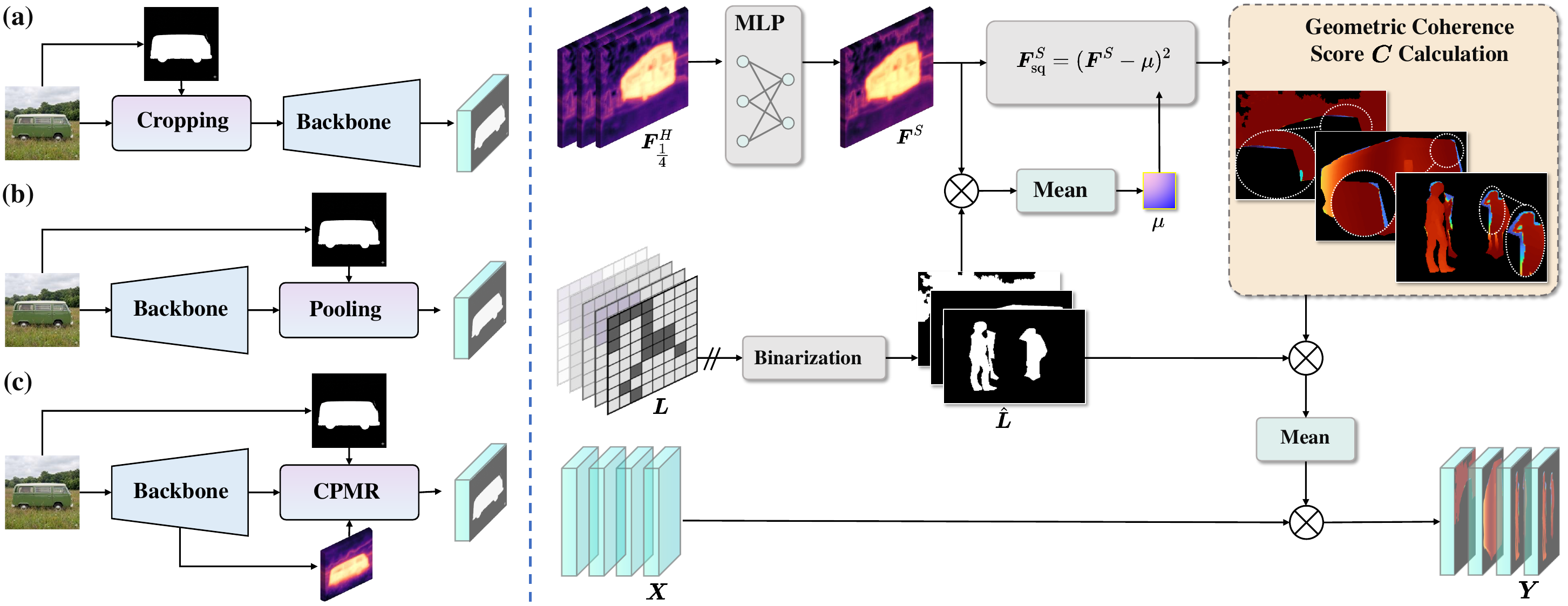}
\centering
 \caption{Comparison of mask embedding extraction methods and details of centroid-purified mask refiner. (a) Mask Cropping: directly feeding image crops into the vision backbone. (b) Mask Pooling: aggregating contextual features within the predicted mask regions. (c) CPMR: deriving purified mask embeddings by filtering out geometrically and semantically inconsistent regions.}
    \label{fig:pooling_frame}
\end{figure*}

As shown in Fig. \ref{fig:pooling_frame}, mask embeddings are typically extracted using mask cropping \cite{ding2022decoupling,liang2023open,xu2022simple} or mask pooling \cite{ghiasi2022scaling, jiao2024collaborative, shan2024open, xu2024gba, yu2023convolutions}. Although mask pooling is widely adopted for its efficiency, it is susceptible to outlier noise from imperfect masks \cite{li2025mask}. To address this limitation, we propose the CPMR module, which refines mask embeddings through centripetal weighted aggregation.

Raw depth map provides limited semantic cues, whereas mask classification requires instance-level geometric–semantic alignment. To bridge this gap, the CPMR module leverages the high-level heterogeneous features $\boldsymbol{F}_{\frac{1}{4}}^H$ from the GCA$^2$ module to guide centroid-purified mask aggregation.
First, a lightweight MLP projects $\boldsymbol{F}{\frac{1}{4}}^H$ into a single-channel response map $\boldsymbol{F}^S\in\mathbb{R}^{1\times \frac{H}{4}\times \frac{W}{4}}$.
Let $\boldsymbol{L}\in\mathbb{R}^{ Q\times \frac{H}{4}\times \frac{W}{4}}$ denote the predicted mask logits, where $Q$ is the number of mask queries.
Then, we detach and binarize it to obtain the coarse query masks $\hat{\boldsymbol{L}}$. 
We further compute the mean of the single-channel response map $\boldsymbol{F}^S$ within each rough query mask, obtaining the instance-level feature-response centroid $\mu$. Subsequently, we derive a squared deviation map $\boldsymbol{F}^S_{\mathrm{sq}}=(\boldsymbol{F}^S-\mu)^2$, which encodes the response deviation of each location from the instance centroid. The squared deviation map is then transformed into a non-negative coherence score $\boldsymbol{C}$ using a Gaussian kernel:
\begin{equation}
\label{eq:cpmr_consist}
\boldsymbol{C}=\exp\!\left(-\frac{\boldsymbol{F}^S_{\mathrm{sq}}}{2\sigma_p^2}\right),
\end{equation}

where $\sigma_p$ is the Gaussian bandwidth. This formulation assigns higher weights to pixels geometrically closer to the instance centroid and suppresses centroid-inconsistent regions.
The final aggregation weight $\boldsymbol{W}$ is computed by masking the score $\boldsymbol{C}$ and normalizing it over the spatial domain:
\begin{equation}
\label{eq:cpmr_weight}
\boldsymbol{W}=\frac{\hat{\boldsymbol{L}} \odot \boldsymbol{C}}{\sum_{h,w}\left(\hat{\boldsymbol{L}} \odot \boldsymbol{C}\right)},
\end{equation}

where $\sum_{h,w}$ denotes summation over the spatial dimensions. 
This step preserves the geometrically consistent core of each mask while suppressing boundary noise and outliers introduced by imperfect segmentation.  
The final pooled context feature $\boldsymbol{Y}$ is obtained by $\boldsymbol{Y}=\boldsymbol{W}\odot\boldsymbol{X}$,
where the mask embeddings $\boldsymbol{X}\in\mathbb{R}^{ C\times \frac{H}{4}\times \frac{W}{4}}$ comes from the mask generator.
By replacing standard mask pooling, the lightweight plug-and-play CPMR module can be seamlessly integrated into existing architectures \cite{shan2024open, xu2024gba, yu2023convolutions} to anchor scattered instance-level mask embeddings to physical entities.

\section{Experiments}
\label{sec:experiments}

\begin{table*}[t]
\centering
\caption{Comparisons with SoTA methods on various datasets. ``LN'' denotes the Localized Narratives dataset \cite{ponttuset2020connecting}. The best results are highlighted in \textbf{bold}.}
\label{tab:sota}
\settablefont
\setlength{\tabcolsep}{4.9pt} 
\begin{adjustbox}{width=\textwidth}
\begin{tabular}{l|c|c|c|ccccc}
    \toprule 
    \rowcolor[HTML]{F2F2F2}
    \multicolumn{1}{l|}{Model} & \multicolumn{1}{c|}{Publication} & \multicolumn{1}{c|}{VLM} & \multicolumn{1}{c|}{Training Dataset} & A-847 & PC-459 & A-150 & PC-59 & PAS-20  \\ 
    
    \hline \hline 
    LSeg \cite{li2022language} & \textcolor{gray}{[ICLR'22]} & ViT-B & PASCAL VOC-15 & - & - & - & - & 47.4  \\
    LSeg+ \cite{ghiasi2022scaling} & \textcolor{gray}{[ECCV'22]} & ALIGN & COCO-Stuff & 2.5 & 5.2 & 13.0 & 36.0 & -  \\
    ZegFormer \cite{ding2022decoupling} & \textcolor{gray}{[CVPR'22]} & ViT-B & COCO-Stuff-156 & 4.9 & 9.1 & 16.9 & 42.8 & 86.2  \\
    ZegFormer$^\dagger$ \cite{ding2022decoupling} & \textcolor{gray}{[CVPR'22]} & ViT-B & COCO-Stuff-156 & 5.6 & 10.4 & 18.0 & 45.5 & 89.5  \\
    OpenSeg \cite{ghiasi2022scaling} & \textcolor{gray}{[ECCV'22]} & ALIGN & COCO Panoptic+LN & 4.4 & 7.9 & 17.5 & 40.1 & -  \\
    OVSeg \cite{liang2023open} & \textcolor{gray}{[CVPR'23]} & ViT-B & COCO-Stuff+COCO Captions& 7.1 & 11.0 & 24.8 & 53.3 & 92.6 \\
    ZegCLIP \cite{zhou2023zegclip} & \textcolor{gray}{[CVPR'23]} & ViT-B & COCO-Stuff-156 & - & - & - & 41.2 & 93.6 \\
    SAN \cite{xu2023side} & \textcolor{gray}{[CVPR'23]} & ViT-B & COCO-Stuff & 10.1 & 12.6 & 27.5 & 53.8 & 94.0 \\
    MAFT+ \cite{jiao2024collaborative} & \textcolor{gray}{[ECCV'24]} & ConvNeXt-B & COCO-Stuff & 13.2 & 14.2 & 33.6 & 55.9 & 93.9 \\
    EOV-Seg (S) \cite{niu2025eov} & \textcolor{gray}{[AAAI'25]} & ResNet50 &  COCO Panoptic & 6.6 & 11.5 & 21.9 & 46.0 & 87.2 \\
    EOV-Seg (M) \cite{niu2025eov} & \textcolor{gray}{[AAAI'25]} & ResNet50x4 &  COCO Panoptic & 7.8 & 12.2 & 25.5 & 51.8 & 91.2 \\
    ELSE-Net \cite{zhao2025excluding} & \textcolor{gray}{[AAAI'25]} & ViT-B & COCO-Stuff & 10.3 & - & 27.9 & 54.3 & 95.1 \\
    \rowcolor[HTML]{F5EDFC}
    \ourmethod (Ours) & -- & ConvNeXt-B & COCO-Stuff & 13.5 & 19.0& 35.3 & 58.9 & 95.9 \\
    
    \hline 
    
    LSeg \cite{li2022language} & \textcolor{gray}{[ICLR'22]} & ViT-L & PASCAL VOC-15 & - & - & - & - & 52.3\\
    OpenSeg \cite{ghiasi2022scaling} & \textcolor{gray}{[ECCV'22]} & ALIGN & COCO Panoptic + LN & 8.1 & 11.5 & 26.4 & 44.8 & - \\
    OVSeg \cite{liang2023open} & \textcolor{gray}{[CVPR'23]} & ViT-L & COCO-Stuff + COCO Captions & 9.0 & 12.4 & 29.6 & 55.7 & 94.5 \\
    ODISE \cite{xu2023open} & \textcolor{gray}{[CVPR'23]} & ViT-L & COCO-Stuff & 11.1 & 14.5 & 29.9 & 57.3 & -  \\
    FC-CLIP \cite{yu2023convolutions} & \textcolor{gray}{[NeurIPS'23]} & ConvNeXt-L & COCO Panoptic & 14.8 & 18.2 & 34.1 & 58.4 & 95.4\\
    SAN \cite{xu2023side} & \textcolor{gray}{[CVPR'23]} & ViT-L & COCO-Stuff & 12.4 & 15.7 & 32.1 & 57.7 & 94.6 \\
    MAFT+ \cite{jiao2024collaborative} & \textcolor{gray}{[ECCV'24]} & ConvNeXt-L &COCO-Stuff & 15.1 & 21.6 & 36.1 & 59.4 & 96.5 \\
    EOV-Seg (L) \cite{niu2025eov} & \textcolor{gray}{[AAAI'25]} & ConvNeXt-L &COCO Panoptic & 12.8 &  16.8 & 32.1 & 56.9 & 94.8 \\
    \hline
    \rowcolor[HTML]{F5EDFC}
    \ourmethod (Ours) & -- & ConvNeXt-L & COCO-Stuff & 15.5 & 21.2 & 36.2 & 59.6 &  95.4  \\
    \bottomrule
\end{tabular}
\end{adjustbox}

\end{table*}

\subsection{Experimental Setting}
\label{subsec:experimental_setting}

\paragraph{\textbf{Datasets}}
Following standard zero-shot evaluation protocols in open-vocabulary segmentation \cite{ghiasi2022scaling,liang2023open,yu2023convolutions}, we train our model on the COCO-Stuff \cite{caesar2018coco} dataset, which provides 118K images annotated with 171 classes. We then perform zero-shot evaluation on standard benchmarks: ADE20K \cite{zhou2019semantic} with the A-847 and A-150 splits, PASCAL-Context \cite{mottaghi2014role} with the PC-459 and PC-59 splits, and PASCAL VOC \cite{everingham2010pascal} with the PAS-20 split. We employ mean Intersection over Union, or mIoU, to evaluate OVS performance. 

\paragraph{\textbf{Implementation Details}}
Our framework extends the FC-CLIP architecture \cite{yu2023convolutions}, using MAFT+ \cite{jiao2024collaborative} as the baseline model. Following prior open-vocabulary segmentation settings \cite{yu2023convolutions,jiao2024collaborative}, we train the model for 80K iterations with the AdamW \cite{loshchilov2017decoupled} optimizer, using a learning rate of $1\times10^{-4}$ and a weight decay of $2\times10^{-5}$. Additional implementation details regarding the batch size, learning rate scheduler, and data augmentations are provided in the supplementary material.

\subsection{Comparisons with State-of-the-art Methods}
\label{sec:sota}

As presented in Table \ref{tab:sota}, we compare our proposed \ourmethod with a representative set of state-of-the-art (SoTA) methods in terms of open-vocabulary segmentation performance. 
For a fair comparison, we categorize methods by VLM backbone scale. It can be observed that \ourmethod achieves leading performance across the majority of datasets. Notably, \ourmethod achieves the strongest results on the A-150 \cite{zhou2019semantic}, A-847 \cite{zhou2019semantic}, and PC-59 \cite{mottaghi2014role} datasets under both Base and Large configurations, further demonstrating the effectiveness of our method. Nevertheless, despite its significant gains on ADE20K, its improvement on PC-459 exhibits different trends across backbone scales. Specifically, while \ourmethod improves mIoU by 4.8\% over the baseline with the base backbone, it experiences a performance regression with the large-scale VLM. We attribute this to the fact that the PC-459 dataset contains fine-grained labels belonging to the same geometric entity, \eg, various components of a building, that often lack clear physical boundaries. For a strong VFM, imposing rigid geometry from noisy geometric priors may suppress its ability to distinguish such categories. These challenges motivate future work on improving the adaptability of geometric anchoring in massive semantic spaces with high category density.



\subsection{Ablation Study}
\label{sec:abla}

\paragraph{\textbf{Component-wise ablations}}
As presented in Table \ref{tab:component}, we first conduct comprehensive ablation experiments across different datasets to evaluate the individual and collective effectiveness of G$^2$TEC, GCA$^2$, and the CPMR module within \ourmethod. Compared with the baseline model, the integration of any individual component consistently improves performance, with each component contributing an increase of over 1.2\% in mIoU on the A-150 \cite{zhou2019semantic} dataset. The optimal result is achieved when all three components are jointly employed. Notably, the exclusion of any proposed module results in a noticeable performance degradation, indicating that each component contributes complementary benefits. 
\begin{table}[!t]
\centering
\settablefont
\caption{Component-wise ablation study across different datasets.}
\label{tab:component}
\setlength{\tabcolsep}{10.5pt}
\begin{tabular}{ccc|ccc}
\toprule[1pt]
\rowcolor[HTML]{F2F2F2}
G$^2$TEC & GCA$^2$ & CPMR & A-847 & A-150 & PAS-20 \\
\hline\hline
& & & 13.2 & 33.6 & 93.9 \\
\checkmark & & & 13.3 & 34.9 & 95.4 \\
& \checkmark & & 13.2 & 34.8 & 95.0 \\
& & \checkmark & 13.4 & 35.0 & 95.5 \\
\checkmark & \checkmark & & 13.3 & 35.0 & 95.5 \\
\checkmark & & \checkmark & \textbf{13.5} & 35.1 & 95.7 \\
& \checkmark & \checkmark & 13.4 & 35.0 & 95.6 \\
\hline
\rowcolor[HTML]{F5EDFC}
\checkmark & \checkmark & \checkmark & \textbf{13.5} & \textbf{35.3} & \textbf{95.9} \\
\bottomrule[1pt]
\end{tabular}
\end{table}

\begin{table}[!t]
\centering
\settablefont
\caption{Ablation of G$^2$TEC module design and inputs.}
\label{tab:scene_prompt}
\setlength{\tabcolsep}{19.5pt}
\begin{tabular}{ll|c}
\toprule[1pt]
\rowcolor[HTML]{F2F2F2}
G$^2$TEC Design & Input & A-150 \\
\hline\hline
Frozen CLIP, static context & -- & 31.6 \\
+ $\mathcal{M}(\cdot)$, dynamic context & -- & 30.2 \\
+ $\mathcal{M}(\cdot)$ $\to$ dynamic Bias & RGB & 33.4 \\
+ $\mathcal{M}(\cdot)$ $\to$ dynamic Bias & RGB-D & 34.7 \\
+ $\mathcal{M}(\cdot)$ $\to$ dynamic token & RGB & 34.1 \\
\hline
\rowcolor[HTML]{F5EDFC}
\textbf{+ $\mathcal{M}(\cdot)$ $\to$ dynamic token} & \textbf{RGB-D} & \textbf{34.9} \\
\bottomrule[1pt]
\end{tabular}
\end{table}

\begin{table}[!t]
\centering
\settablefont
\caption{Comparison among various designs of GCA$^2$ module on the A-150 \cite{zhou2019semantic} dataset.}
\label{tab:regional_bias}
\setlength{\tabcolsep}{17.5pt}
\begin{tabular}{l|cc}
\toprule[1pt]
\rowcolor[HTML]{F2F2F2}
GCA$^2$ Architecture & A-150 & A-847 \\
\hline\hline
W/O Geometric-Consistency Bias & 33.6 & 13.2 \\
frozen VFM & 33.1 & 12.9 \\
frozen VFM + Bias & 34.2 & 13.4 \\
frozen VFM + Interactor & 34.0 & 13.4 \\
\hline
\rowcolor[HTML]{F5EDFC}
\textbf{frozen VFM + Bias + Interactor} & \textbf{34.8} & \textbf{13.5} \\
\bottomrule[1pt]
\end{tabular}
\end{table}

\begin{figure}[!t]
\centering
\includegraphics[width=0.89\linewidth]{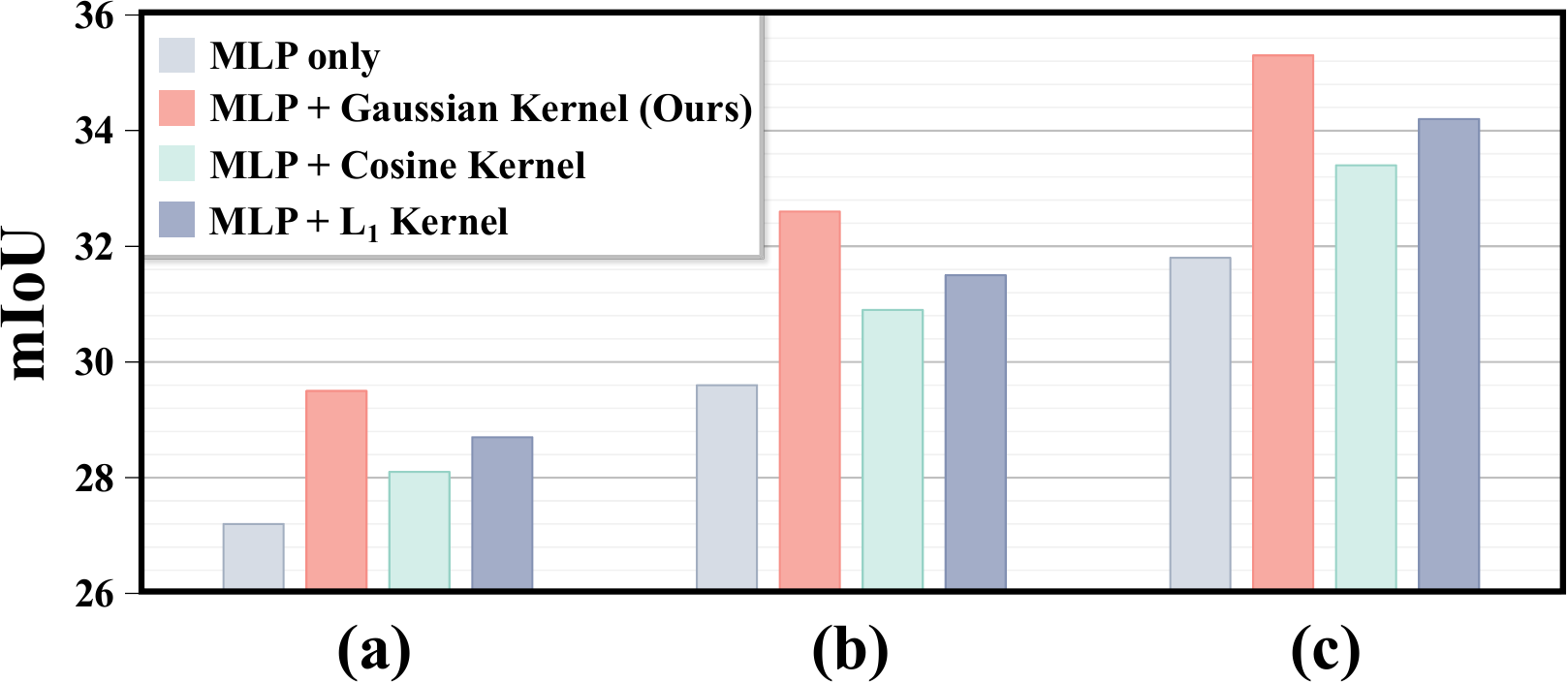}
\caption{Ablation study of the CPMR module across different designs and geometric feature inputs: (a) raw relative depth map, (b) middle-level geometric features from GCA$^2$ module, and (c) high-level geometric-contextual features from the mask generator.}
\label{fig:pooling_tabel}
\end{figure}

\paragraph{\textbf{Effect of Global-Geometry Text Embedding Calibrator}}
\label{sec:abla_prompt}

\begin{figure}[t]
\centering
\includegraphics[width=0.9\columnwidth]{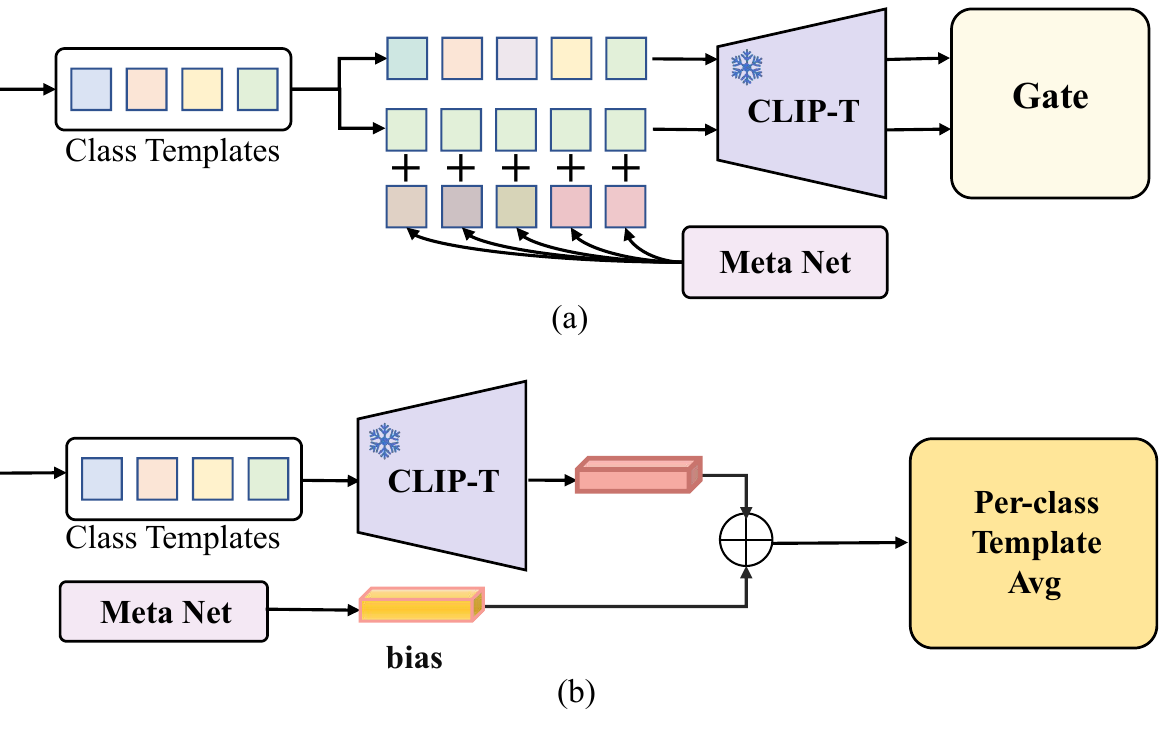}
\caption{Comparison of G$^2$TEC design variants: (a) utilizing a meta-Net to produce dynamic bias, and (b) our proposed design that generates dynamic context tokens to explicitly condition the input prompt sequence.}
\label{fig:supp_g2c}
\end{figure}

To investigate the effectiveness of the G$^2$TEC module, we evaluate different prompt learning strategies and feature inputs, as summarized in Table~\ref{tab:scene_prompt} and illustrated in Fig.~\ref{fig:supp_g2c}. Specifically, the dynamic bias variant in Fig.~\ref{fig:supp_g2c}(a) employs a meta-Net to generate additive biases that directly modify the output embeddings, bypassing the CLIP Text Encoder (CLIP-T). In contrast, our proposed dynamic token design in Fig.~\ref{fig:supp_g2c}(b) injects learnable context tokens into the input prompt sequence, allowing geometric priors to interact with semantic concepts through the self-attention layers of CLIP-T. As shown in Table~\ref{tab:scene_prompt}, naively introducing an MLP without auxiliary features reduces mIoU from 31.6\% to 30.2\%, suggesting that unconstrained prompt learning may disturb the pre-trained text representations. By comparison, dynamic tokens consistently outperform dynamic biases, achieving 34.1\% versus 33.4\% with RGB features and 34.9\% versus 34.7\% with RGB-D features. This improvement suggests that conditioning prompts within CLIP-T better preserves pre-trained cross-modal alignment than directly modifying output embeddings. Furthermore, incorporating RGB-D features improves mIoU by 0.8--1.3 percentage points over RGB-only inputs, supporting our hypothesis in Sect.~\ref{sec:intro} that global geometric priors help bridge scattered semantic representations and mask proposals by anchoring them to physical entities.

\paragraph{\textbf{Effect of Geometric-Contextual Anchor Aggregator}}
\label{sec:abla_regional}
We further investigate the impact of different designs of the GCA$^2$ module. As shown in Table \ref{tab:regional_bias}, directly using frozen VFM leads to worse performance than the baseline model, because the frozen VFM cannot effectively enhance the fine-grained perception without proper task-specific adaptation. As anticipated in Sect. \ref{sec:region}, equipping the frozen VFM with both the interactor and geometric-consistency bias leads to accurate segmentation results, highlighting the necessity of both geometric context injection and geometric-consistency bias. Further ablations on the GCA$^2$ designs are provided in the supplementary material.

\paragraph{\textbf{Effect of Centroid-Purified Mask Refiner}}
\label{sec:abla_pooling}

\begin{figure}[t!]
\centering
\includegraphics[width=0.48\textwidth]{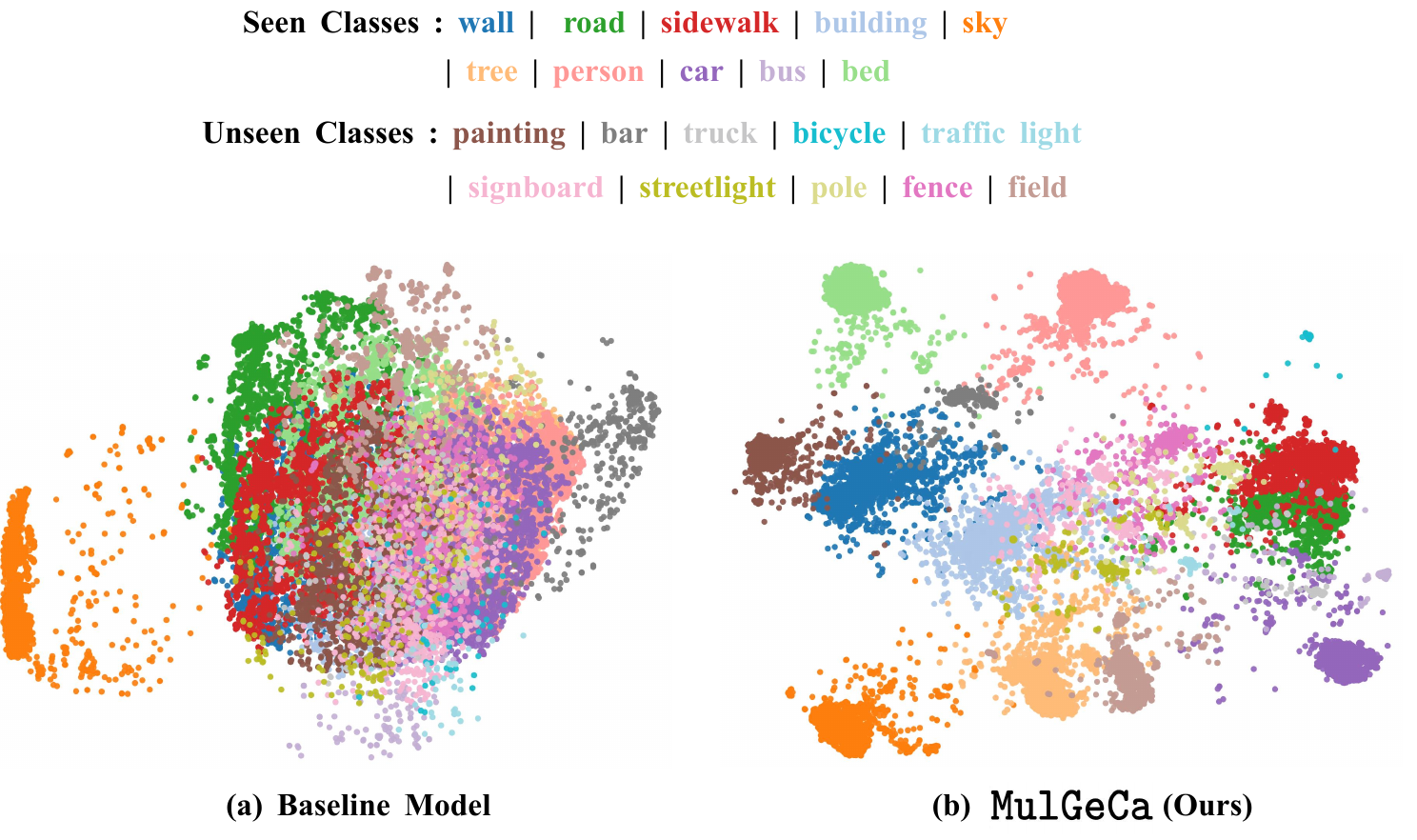}
\centering
\caption{t-SNE embeddings of the feature space from (a) the baseline model and (b) \ourmethod. Each point is colored by its semantic class.}
  \label{fig:tsne}
\end{figure}

As shown in Fig. \ref{fig:pooling_tabel}, we evaluate the CPMR module across various kernel designs and inputs, with different kernel formulations provided in the supplementary material. Notably, the MLP + Gaussian kernel design demonstrates superior performance. This indicates that a simple MLP alone may be insufficient for modeling complex spatial relationships, whereas the Gaussian kernel further suppresses noisy responses and refines the predicted masks. Moreover, performance steadily improves as the input evolves from raw depth maps to semantically enriched features, which offer richer context and geometric cues for centroid purification.

\subsection{Qualitative Study}
\label{sec:quality}

\begin{figure*}[t!]
\centering
\includegraphics[width=0.99\textwidth]{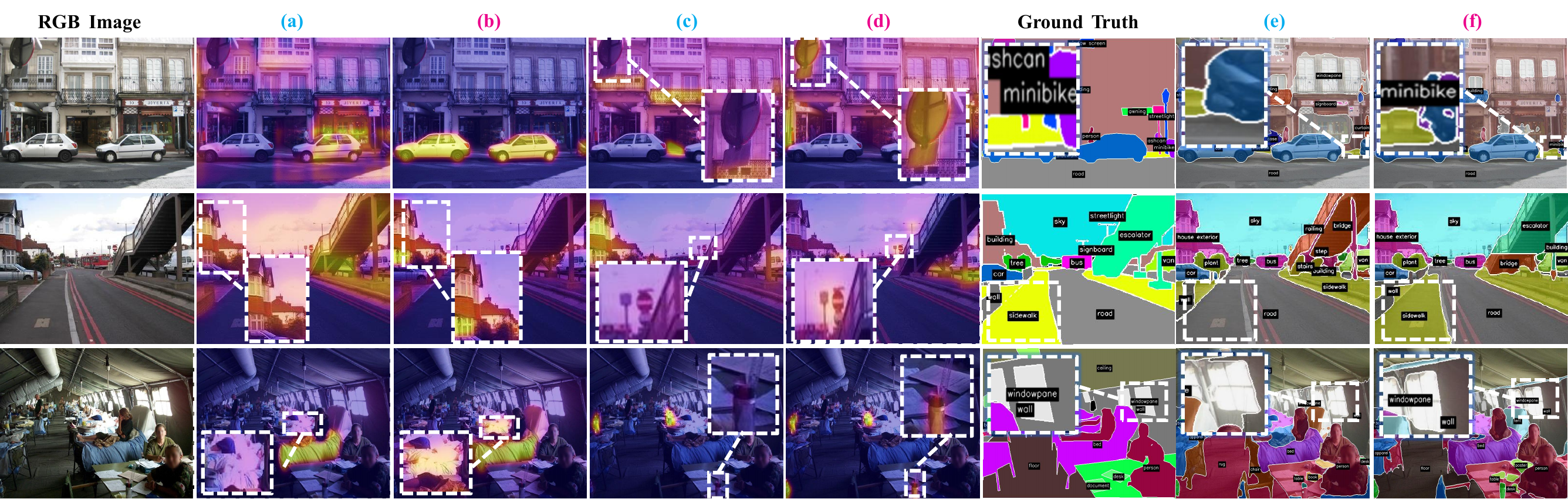}
\centering
\caption{Qualitative comparisons of prediction probabilities and segmentation results. \textcolor{cyan}{(a)}, \textcolor{cyan}{(c)}, and \textcolor{cyan}{(e)} are the prediction probabilities and final prediction results of the baseline model. \textcolor{magenta}{(b)}, \textcolor{magenta}{(d)}, and \textcolor{magenta}{(f)} are the corresponding outputs of \ourmethod.}
    \label{fig:cam}
\end{figure*} 

\begin{table*}[t]
\centering
\caption{Depth-source and controlled-corruption study on A-150. All models are trained for 10K iterations under the same protocol.}
\label{tab:supp_depth_estimators}
\label{tab:supp_depth_quality}
\setlength{\tabcolsep}{22.5pt}
\begin{tabular}{llllc}
\toprule
\rowcolor[HTML]{F2F2F2}
Group & Depth source & Variant/venue & Corruption & A-150 \\
\midrule
Control & No depth & -- & Removed & 32.7 \\
Control & Aligned depth & -- & Mild Gaussian noise & 34.3 \\
Control & Aligned depth & -- & Strong Gaussian noise & 34.0 \\
Control & Aligned depth & -- & Shuffled & 32.7 \\
\midrule
Estimator & Depth Anything V2 \scriptsize\clgray{[Neurips'24]} \cite{yang2024depth} & Small & None & 34.2 \\
\rowcolor{resultpurple}
Estimator & Depth Anything V2 \scriptsize\clgray{[Neurips'24]} \cite{yang2024depth} & Base & None & \textbf{34.5} \\
Estimator & Depth Anything V2 \scriptsize\clgray{[Neurips'24]} \cite{yang2024depth} & Large & None & \textbf{34.5} \\
Estimator & Depth Anything V2 \scriptsize\clgray{[Neurips'24]} \cite{yang2024depth} & Small & Gaussian noise & 33.5 \\
Estimator & Depth Anything V2 \scriptsize\clgray{[Neurips'24]} \cite{yang2024depth} & Base & Gaussian noise & 33.9 \\
Estimator & Depth Anything V2 \scriptsize\clgray{[Neurips'24]} \cite{yang2024depth} & Large & Gaussian noise & 34.0 \\
Estimator & SQLdepth \scriptsize\clgray{[AAAI'24]} \cite{wang2024sqldepth} & -- & None & 34.3 \\
Estimator & Mono-ViFI \scriptsize\clgray{[ECCV'24]} \cite{liu2024mono} & -- & None & 34.1 \\
Estimator & Depth Pro \scriptsize\clgray{[ICLR'25]} \cite{bochkovskiy2025depth} & -- & None & 34.4 \\
Estimator & SC-DepthV3 \scriptsize\clgray{[TPAMI'24]} \cite{sun2023sc} & -- & None & 33.9 \\
\bottomrule
\end{tabular}
\end{table*}

\begin{table*}[t]
\centering
\caption{Accuracy and computational cost comparison with recent OVS methods.}
\label{tab:supp_recent_comparison}
\setlength{\tabcolsep}{16.5pt}
\begin{tabular}{llcccccc}
\toprule
\rowcolor[HTML]{F2F2F2}
Scale & Method & A-847 & PC-459 & A-150 & PC-59 & PAS-20 & FLOPs (G) \\
\midrule
Base & CAT-Seg \scriptsize\clgray{[CVPR'24]} \cite{cho2024cat} & 12.0 & 19.0 & 31.8 & 57.5 & 94.6 & 1073.41 \\
Base & CorrCLIP \scriptsize\clgray{[ICCV'25]} \cite{corrclip2025} & -- & -- & 24.6 & -- & 87.8 & 366.35 \\
\rowcolor{resultpurple}
Base & \ourmethod & {13.5} & 19.0 & 35.3 & 58.9 & 95.9 & 193.19 \\
\midrule
Large & CAT-Seg \scriptsize\clgray{[CVPR'24]} \cite{cho2024cat} & 16.0 & 23.8 & 37.9 & 63.3 & 97.0 & 1976.40 \\
Large & CorrCLIP \scriptsize\clgray{[ICCV'25]} \cite{corrclip2025} & -- & -- & 26.9 & -- & 90.8 & 564.89 \\
\rowcolor{resultpurple}
Large & \ourmethod & 15.5 & 21.2 & 36.2 & 59.6 & 95.4 & 851.37 \\
\bottomrule
\end{tabular}
\end{table*}

\paragraph{\textbf{Qualitative Comparisons}}
As shown in Figs. \ref{fig:cam}\textcolor{cyan}{(a)} and \textcolor{cyan}{(c)}, the baseline model frequently suffers from scattered feature activations, assigning high probabilities to irrelevant backgrounds or failing to separate from neighboring objects. In contrast, \ourmethod produces more localized and accurate probability maps, as illustrated in Figs. \ref{fig:cam}\textcolor{magenta}{(b)} and \textcolor{magenta}{(d)}. Additionally, the baseline model exhibits over-segmented or hallucinated prediction results in cluttered scenes, whereas \ourmethod produces sharper object boundaries and better segmentation results (see Figs. \ref{fig:cam}\textcolor{cyan}{(e)} and \textcolor{magenta}{(f)}).
This further highlights the effectiveness of \ourmethod to anchor scattered semantic representations to physical entities. More comparisons across indoor and outdoor scenes are provided in the supplementary material.

\paragraph{\textbf{T-SNE Visualization of Dense Embeddings}}
\label{sec:abla_regional_vis}
Fig. \ref{fig:tsne} shows t-SNE visualizations of feature embeddings from the baseline and \ourmethod on A-150 \cite{zhou2019semantic}. The baseline produces highly entangled embeddings without clear decision boundaries, whereas \ourmethod yields well-separated semantic clusters across seen and unseen categories.

\subsection{Depth Quality and Spatial Correspondence}
We keep RGB images, labels, segmentation architecture, optimizer, augmentations, and evaluation fixed, and vary the depth source or corruption. All variants in Table~\ref{tab:supp_depth_estimators} use 10K training iterations. Aligned Depth Anything V2 depth reaches 34.2--34.5 on A-150, compared with 32.7 without depth. Shuffled depth also obtains 32.7, supporting the importance of spatial correspondence rather than an arbitrary auxiliary signal. Gaussian perturbations degrade each Depth Anything V2 variant, while alternative estimators still improve over the no-depth setting.

\subsection{Architectural Transfer and Recent Comparisons}
To evaluate transfer beyond the MAFT+/FC-CLIP pipeline, we insert G$^2$TEC into CAT-Seg. Table~\ref{tab:supp_cat_plugin} shows gains of 2.9, 0.7, and 0.8 points on A-150, PC-59, and PAS-20, respectively. This supports the portability of scene-level text calibration to cost aggregation; it does not establish transfer of the entire three-module~framework.

Table~\ref{tab:supp_recent_comparison} compares additional recent methods. The Base model exceeds CAT-Seg and CorrCLIP on A-150 and PAS-20, using 18.0\% of CAT-Seg's reported FLOPs. These comparisons describe architecture-dependent accuracy--cost trade-offs rather than uniform superiority.

\begin{figure*}[t]
    \centering
    \includegraphics[width=0.99\textwidth]{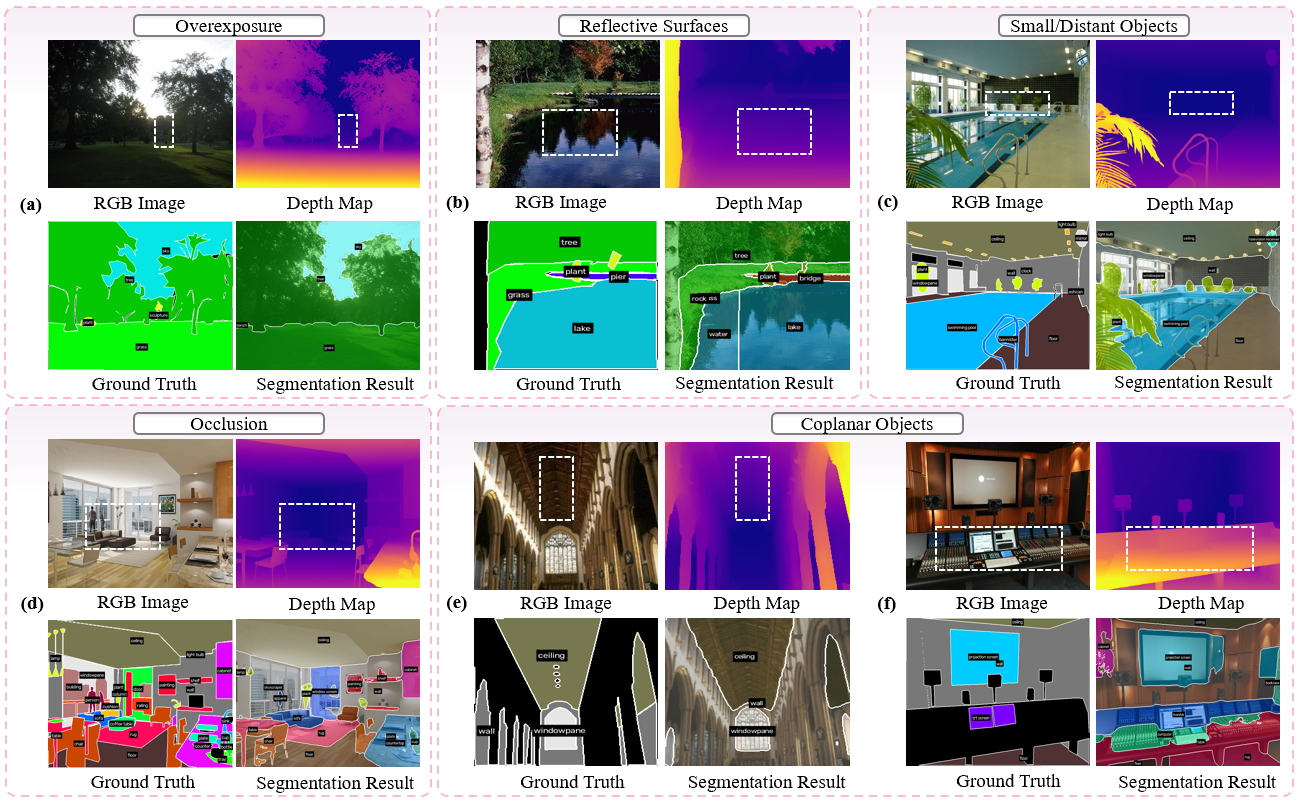}
    \caption{Representative failure cases under unreliable or insufficient geometric cues. The examples cover overexposure, reflective surfaces, small or distant objects, occlusion, and coplanar objects. White dashed boxes highlight regions where estimated depth loses a valid boundary or where semantic distinctions have no corresponding depth discontinuity.}
    \label{fig:supp_failure}
\end{figure*}

\begin{table*}[t]
\centering
\caption{Failure conditions, violated assumptions, and affected modules.}
\label{tab:supp_failure_mechanisms}
\setlength{\tabcolsep}{6pt}
\renewcommand{\arraystretch}{1.1}
\begin{tabularx}{\textwidth}{>{\raggedright\arraybackslash}p{0.24\textwidth}>{\raggedright\arraybackslash}p{0.32\textwidth}>{\raggedright\arraybackslash}X}
\toprule
\rowcolor[HTML]{F2F2F2}
Failure Cases & Violated Geometric Information & Module-Level Effect \\
\midrule
Extreme lighting, transparency, or reflection & Flat, fragmented, or false depth boundaries; RGB--depth misalignment & G$^2$TEC receives distorted global depth cues; GCA$^2$ and CPMR propagate unreliable depth boundaries \\
Small or distant objects & True boundaries are smoothed or missed & Weakened depth contrast provides insufficient boundary guidance in GCA$^2$ and CPMR \\
Crowding and severe occlusion & Incorrect foreground--background order or merged instances & GCA$^2$ and CPMR may bias attention across occluded object boundaries \\
Coplanar materials, functions, or parts & Semantics change without a depth change & Continuous depth can preserve attention across semantic transitions and over-smooth fine-grained responses in GCA$^2$ and CPMR \\
\bottomrule
\end{tabularx}
\end{table*}

\begin{table}[t]
\centering
\caption{Plug-and-play G$^2$TEC experiment with CAT-Seg.}
\label{tab:supp_cat_plugin}
\setlength{\tabcolsep}{14pt}
\begin{tabular}{lccc}
\toprule
\rowcolor[HTML]{F2F2F2}
Setting & A-150 & PC-59 & PAS-20 \\
\midrule
CAT-Seg \cite{cho2024cat} baseline & 31.8 & 57.5 & 94.6 \\
\rowcolor{resultpurple}
CAT-Seg + G$^2$TEC & \textbf{34.7} & \textbf{58.2} & \textbf{95.4} \\
\bottomrule
\end{tabular}
\end{table}


\section{Discussion}

\subsection{Failure Cases and Scope of the Geometric Assumption}
\label{sec:supp_failure_mechanisms}

Geometric calibration assumes that estimated depth preserves RGB-aligned relative boundaries, surface continuity, and foreground--background ordering, and that semantic boundaries have some correspondence with depth discontinuities or surface organization. Fig.~\ref{fig:supp_failure} shows violations of these assumptions: overexposure and reflection distort depth in Figs.~\ref{fig:supp_failure}(a)--(b), small or distant objects are omitted in Fig.~\ref{fig:supp_failure}(c), and occlusion weakens foreground--background ordering in Fig.~\ref{fig:supp_failure}(d). Figs.~\ref{fig:supp_failure}(e)--(f) show coplanar semantic distinctions without depth discontinuities. Table~\ref{tab:supp_failure_mechanisms} traces these violations through the three modules.

\subsection{Category-Level Quantitative Analysis}
\label{sec:supp_category_groups}

We fix four category groups in advance and select 10 images containing the corresponding categories for each group, yielding 40 images in total. MAFT+ and \ourmethod use the same images, category mapping, resolution, and evaluation code. We calculate mIoU over the categories included in each group, with the quantitative results reported in Table \ref{tab:supp_category_miou}.

\begin{table}[t]
\centering
\caption{Category-group mIoU on the fixed 40-image subset.}
\label{tab:supp_category_miou}
\setlength{\tabcolsep}{12.5pt}
\begin{tabular}{lccc}
\toprule
\rowcolor[HTML]{F2F2F2}
Category group & MAFT+ & \ourmethod & $\Delta$ mIoU \\
\midrule
Object-like & 31.74 & 39.58 & \textbf{+7.84} \\
Stuff-like & 68.81 & 70.34 & +1.54 \\
Part/material-like & 41.28 & 40.23 & -1.06 \\
Thin/distant objects & 27.82 & 28.69 & +0.87 \\
\bottomrule
\end{tabular}
\end{table}

Object-like categories benefit most because depth ordering and occlusion boundaries often align with semantic boundaries. Surface continuity also helps stuff-like classes. Thin or distant boundaries can be smoothed by low-resolution depth, while coplanar parts and materials can change semantics without a corresponding depth change. The latter case explains the decrease for part/material-like categories and the relatively limited improvement on fine-grained PC-459 labels.



\subsection{Module-Level Sensitivity to Depth Perturbation}
\label{sec:supp_module_sensitivity}
To localize how depth estimation errors propagate through our framework, we retain clean depth inputs for two modules while injecting Gaussian noise solely into the depth-feature input of the remaining module. Table~\ref{tab:supp_module_noise} shows that perturbing any single module leads to a slight degradation in A-150 mIoU compared to the clean-depth baseline (34.5). Because the numerical differences among perturbing G$^2$TEC (34.3), CPMR (34.1), and GCA$^2$ (34.0) are small, this experiment indicates a shared sensitivity to depth quality across the architecture rather than establishing a statistically significant robustness ranking among the three modules.

\begin{table}[t]
\centering
\caption{Module-level sensitivity to depth perturbation on A-150.}
\label{tab:supp_module_noise}
\setlength{\tabcolsep}{29pt}
\begin{tabular}{lc}
\toprule
\rowcolor[HTML]{F2F2F2}
\rowcolor[HTML]{F2F2F2}
Perturbed module & A-150 \\
\midrule
\rowcolor{resultpurple}
None; clean depth for all modules & \textbf{34.5} \\
G$^2$TEC & 34.3 \\
GCA$^2$ & 34.0 \\
CPMR & 34.1 \\
\bottomrule
\end{tabular}
\end{table}

\section{Conclusion and Future Work}
\label{sec:conclusion}

In this paper, we proposed \ourmethod, a multi-level geometric calibration framework that addresses the ``Bag-of-Words'' behavior in OVS by anchoring scattered semantic representations to physical entities at the scene, region, and instance levels through the G$^2$TEC, GCA$^2$, and CPMR modules. Extensive experiments validated the effectiveness of our novel contributions and the superior performance of \ourmethod. One limitation is that the framework relies on the quality of geometric priors, which may be unreliable under extreme lighting or transparent surfaces. Future work will explore jointly learning geometric and semantic representations and extending \ourmethod to video open-vocabulary segmentation with temporal geometric consistency.

{
    \small
    \bibliographystyle{IEEEtran}
    \bibliography{main}
}

\newpage

\title{\ourmethod: Anchoring Scattered Semantic Representations\\ to Physical Entities\\
 -Supplementary Material-}

\author{
Sicen Guo$^{\orcidicon{0009-0000-8079-8056}\,}$,
Han Luo$^{\orcidicon{0009-0003-4338-3363}\,}$,
Yukki Hong$^{\orcidicon{0009-0001-0800-4343}\,}$,
Jiahang Li$^{\orcidicon{0009-0005-8379-249X}\,}$,
Ruiheng Wang$^{\orcidicon{0009-0003-3711-4458}\,}$,
Jin Wu$^{\orcidicon{0000-0001-5930-4170}\,}$,\\
Wei Ye$^{\orcidicon{0000-0002-3784-7788}\,}$,
Hanli Wang$^{\orcidicon{0000-0002-9999-4871}\,}$,~\IEEEmembership{Senior Member,~IEEE},
Rui Fan$^{\orcidicon{0000-0003-2593-6596}\,}$,~\IEEEmembership{Senior Member,~IEEE}%
}

\twocolumn[{
\mulgecasuppTitle
}]

\begingroup
\definecolor{toclightblue}{RGB}{66, 133, 244} 
\hypersetup{linkcolor=toclightblue}
\setcounter{tocdepth}{2}
\footnotesize
\setlength{\parskip}{0pt}
\etocsettagdepth{mainmatter}{none}
\etocsettagdepth{appendixmatter}{subsection}
\tableofcontents
\endgroup

In this supplementary material, we provide additional methodological details and experimental analyses to complement the main text. We first present the mathematical formulations of the Gaussian, $L_1$, and cosine kernels used in CPMR and describe the datasets, implementation details, training settings, and evaluation protocol. We then assess computational cost through parameter decomposition, segmentation-core efficiency, and end-to-end latency and memory measurements that include monocular depth estimation. Further controlled studies examine VLM backbone scale, VFM initialization, input resolution, the contribution of geometric cues beyond additional feature capacity, and the stability of component contributions across five random seeds. We also compare \ourmethod with representative depth-aware segmentation frameworks and recent open-vocabulary segmentation methods, evaluate the transferability of G$^2$TEC to CAT-Seg, and provide extended state-of-the-art comparisons, per-category confusion analyses, and ablations on the Meta-Net architecture and geometric-bias hyperparameters. Grounding-based controls and generalized zero-shot evaluation further examine alternative auxiliary priors and generalization to unseen categories. Additional qualitative comparisons of prediction probabilities and segmentation results in indoor and outdoor scenes illustrate the effects of geometric calibration on semantic localization and boundary delineation. Finally, we clarify the scope of estimated relative depth, the interpretation of feature-response centroids, and the relationship between affinity and log-bias bounds, and discuss broader applications and future research directions.

\section{Discussions}
\subsection{Mathematical Formulations of Centroid-Purified Kernels}

In the CPMR ablation study in the main text, we evaluate various kernel designs and geometric inputs. This section provides the mathematical definitions of the three kernel designs involved in the ablation experiments.

All kernels are based on the deviation between the single-channel response map $\boldsymbol{F}^S$ and its calculated geometric centroid $\mu$ within the rough query mask $\hat{\boldsymbol{L}}$. The mathematical definitions of the three kernel designs are expressed as follows:
\paragraph{\textbf{Gaussian Kernel (Ours)}} This is the default configuration proposed in our \ourmethod. It utilizes the squared deviation feature $\boldsymbol{F}^S_{\mathrm{sq}} = (\boldsymbol{F}^S - \mu)^2$ to generate smooth, distance-aware weighting:
\begin{equation}
\label{eq:appendix_gaussian}
\boldsymbol{C}_{\text{Gaussian}} = \exp \left( -\frac{(\boldsymbol{F}^S - \mu)^2}{2\sigma_p^2} \right),
\end{equation}
where $\sigma_p > 0$ is the Gaussian bandwidth that controls the softness of the centripetal weighting. The non-linear decay of the Gaussian kernel ensures that pixels closer to the geometric core receive higher weights, effectively suppressing boundary noise.

\paragraph{\textbf{$L_1$ Kernel}} The $L_1$ kernel employs absolute distance rather than squared distance. Compared to the Gaussian kernel, it exhibits linear sensitivity to deviations:
\begin{equation}
\label{eq:appendix_l1}
\boldsymbol{C}_{L_1} = \exp \left( -\frac{|\boldsymbol{F}^S - \mu|}{\sigma_p} \right).
\end{equation}
Experimental results demonstrate that it is less robust than the Gaussian kernel when handling complex boundaries due to its slower decay rate.


\paragraph{\textbf{Cosine Kernel}} This kernel evaluates the directional alignment between the response values and the centroid. For the single-channel response map $\boldsymbol{F}^S$, it is defined as follows:
\begin{equation}
\label{eq:appendix_cosine}
\boldsymbol{C}_{\text{Cosine}} = \frac{\boldsymbol{F}^S \cdot \mu}{\|\boldsymbol{F}^S\| \|\mu\|}.
\end{equation}
Notably, for single-channel scalars, this formulation essentially degenerates into a constant value of 1 when both $\boldsymbol{F}^S$ and $\mu$ are positive. Unlike the Gaussian or $L_1$ kernels that leverage absolute spatial distances, the Cosine kernel fails to generate effective spatial weight gradients in a scalar feature space. This mathematical limitation prevents the module from performing meaningful geometric purification, explaining its significantly inferior performance in our ablation studies.

\section{Datasets Information}
We use the COCO-Stuff \cite{caesar2018coco} dataset as the training dataset and evaluate generalizability of our proposed \ourmethod in a cross-dataset setting on the ADE20K \cite{zhou2019semantic}, Pascal-Context \cite{mottaghi2014role}, and Pascal-VOC \cite{everingham2010pascal} datasets.

\noindent \textbf{COCO-Stuff 164K} \cite{caesar2018coco} is a large-scale dense semantic segmentation dataset with 171 categories, including 80 thing classes and 91 stuff classes. Following standard open-vocabulary protocols, we use its training split as the dataset domain for model training.

\noindent \textbf{ADE20K} \cite{zhou2019semantic} is a scene parsing benchmark containing over 25K images. We report results on both A-150 which contains 150 classes and A-847 which consists of 847 classes, providing standard and fine-grained open-vocabulary evaluation settings respectively.

\noindent \textbf{Pascal-Context} \cite{mottaghi2014role} is built on the PASCAL benchmark and provides pixel-level annotations at different granularities. We evaluate on PC-59 and PC-459 to test robustness across medium- and large-vocabulary label spaces.

\noindent \textbf{Pascal-VOC} \cite{everingham2010pascal} is a classic semantic segmentation benchmark with 20 foreground object categories. We use the PAS-20 split to assess generalizability on common object-centric categories.

This multi-benchmark protocol enables a comprehensive evaluation of our geometric-aware representations across different semantic granularities and dataset domains.

\section{Additional Experimental Results}

Unless otherwise stated, the controlled studies fix the RGB input, segmentation network, optimizer, augmentation, and evaluation protocol. Depth-control variants are trained for 10K iterations and evaluated on A-150. The following analyses complement the full-training results in the main paper.

\subsection{Implementation Details}
 \textbf{Framework Architecture.} All experiments are conducted on a single NVIDIA RTX 3090 GPU. Our model is implemented based on the Detectron2 \cite{wu2019detectron2} library in PyTorch. We utilize OpenCLIP ConvNeXt-Base and the ViT-B/16 variant of DINOv2 \cite{oquab2023dinov2} as the base VLM and VFM, respectively. The input depth maps are generated by Depth Anything V2 \cite{yang2024depth}, which uses a DINOv2 backbone; this estimator is distinct from the frozen DINOv2 VFM used inside GCA$^2$. The VFM remains frozen apart from the task-relevant adaptation modules and a small number of learnable scalar parameters.

\textbf{Data Augmentation.} During the training phase on COCO-Stuff, we apply synchronized augmentations to both RGB and depth images. This includes random horizontal flipping with a 0.5 probability, random rescaling with a ratio between 0.1 and 2.0, and color jittering. Finally, the inputs are randomly cropped to a fixed resolution of 384 $\times$ 384 pixels. This extensive augmentation strategy facilitates robust cross-modal alignment in diverse driving and indoor scenes.

\textbf{Training Strategy.} We optimize the model for 80k iterations using the AdamW optimizer with a base learning rate of 1e-4 and a weight decay of 2e-5. We employ a Poly learning rate decay policy with a power factor of 0.9, and the total batch size is set to 4. 
To accelerate training and reduce VRAM consumption, automatic mixed precision, abbreviated as AMP, is enabled throughout the optimization process.

\textbf{Evaluation Metrics.} We report mean Intersection over Union, abbreviated as mIoU, as the primary metric. For inference, we adopt sliding-window inference at a base scale of 1,024 $\times$ 1,024. All results are obtained using the standard Detectron2 evaluation pipeline to ensure fair comparison and reproducibility.

\subsection{Computational Cost and End-to-End Efficiency}
\label{sec:supp_efficiency}

\begin{table}[t]
\centering
\caption{Model-complexity comparison on an NVIDIA RTX PRO 6000 at $384\times384$.}
\label{tab:computational_efficiency}
\setlength{\tabcolsep}{10pt}
\begin{tabular}{lcc}
\toprule
\rowcolor[HTML]{F2F2F2}
Method & Total (M) $\downarrow$ & Trainable (M) $\downarrow$ \\
\midrule
CAT-Seg \scriptsize\clgray{[CVPR'24]} \cite{cho2024cat} & 154.29 & 25.12 \\
EBSeg \scriptsize\clgray{[CVPR'24]} \cite{shan2024open} & 261.83 & 26.62 \\
MAFT+ \scriptsize\clgray{[ECCV'24]} \cite{jiao2024collaborative} & 381.19 & 109.98 \\
Mask-Adapter \scriptsize\clgray{[CVPR'25]} \cite{li2025mask} & 196.25 & 14.81 \\
\rowcolor{resultpurple}
\ourmethod, Ours & 385.56 & 207.14 \\
\bottomrule
\end{tabular}
\end{table}

\begin{table}[t]
\centering
\caption{Inference-efficiency comparison under the same protocol.}
\label{tab:inference_efficiency}
\setlength{\tabcolsep}{16pt}
\begin{tabular}{lcc}
\toprule
\rowcolor[HTML]{F2F2F2}
Method & FLOPs (G) $\downarrow$ & FPS $\uparrow$ \\
\midrule
CAT-Seg \scriptsize\clgray{[CVPR'24]} \cite{cho2024cat} & 1073.41 & 9.31 \\
EBSeg \scriptsize\clgray{[CVPR'24]} \cite{shan2024open} & 6401.92 & 25.57 \\
MAFT+ \scriptsize\clgray{[ECCV'24]} \cite{jiao2024collaborative} & 87.28 & 13.18 \\
Mask-Adapter \scriptsize\clgray{[CVPR'25]} \cite{li2025mask} & 80.81 & 11.67 \\
\rowcolor{resultpurple}
\ourmethod, Ours & 193.19 & 19.77 \\
\bottomrule
\end{tabular}
\end{table}

To provide a comprehensive evaluation of computational efficiency, we compare \ourmethod with representative open-vocabulary segmentation methods in terms of inference throughput, trainable parameters, and FLOPs. All models are evaluated using synthetic inputs on a single NVIDIA RTX PRO 6000 GPU with a batch size of 1 and an input resolution of 384 $\times$ 384 pixels. RGB and estimated depth are represented as separate three-channel tensors. During evaluation, all models are set to evaluation mode with gradient computation disabled. The reported runtime excludes data loading, disk I/O, visualization, and metric evaluation. After warm-up, FPS is averaged over 100 forward passes with CUDA synchronization, and FLOPs are estimated using \texttt{fvcore.nn.FlopCountAnalysis}.

As shown in Table~\ref{tab:computational_efficiency} and Table~\ref{tab:inference_efficiency}, different methods exhibit distinct trade-offs between throughput and model complexity. Under this isolated segmentation-core protocol, \ourmethod achieves 19.77 FPS with 207.14M trainable parameters and 193.188 GFLOPs. The additional cost mainly arises from processing RGB-D input and performing geometry-aware cross-modal feature interaction. Complete online measurements that additionally include depth estimation are reported in Sect.~\ref{sec:supp_complete_efficiency}.

\label{sec:supp_complete_efficiency}

\begin{table*}[t]
\centering
\caption{Parameter decomposition of the complete model.}
\label{tab:supp_module_parameters}
\settablefont
\setlength{\tabcolsep}{5pt}
\begin{tabularx}{\textwidth}{ll>{\raggedright\arraybackslash}Xcc}
\toprule
\rowcolor[HTML]{F2F2F2}
Component group & Module & Functional role & Total (M) & Trainable (M) \\
\midrule
\multirow{4}{*}{MAFT+ core}
& CLIP-V & RGB visual encoding & 88.22 & 88.22 \\
& CLIP-T & Class-text encoding & 91.16 & 0.00 \\
& Mask Generator & Pixel and mask decoding & 20.66 & 20.66 \\
& OV Classifiers + CDT & Open-vocabulary classification & 2.05 & 2.05 \\
\midrule
\multirow{5}{*}{\ourmethod addition}
& Depth SPM & Depth visual encoding & 88.22 & 87.56 \\
& GCA$^2$ VFM & Geometric feature backbone & 85.94 & 0.59 \\
& G$^2$TEC & Scene-level text calibration & 0.55 & 0.55 \\
& GCA$^2$ Generator and Interactor & Region-level geometric interaction & 9.25 & 9.25 \\
& CPMR & Instance-level mask refinement & 0.05 & 0.05 \\
\midrule
\rowcolor{resultpurple}
\multicolumn{3}{l}{Complete \ourmethod, excluding teacher} & \textbf{385.56} & \textbf{207.14} \\
\bottomrule
\end{tabularx}
\end{table*}

\begin{table*}[t]
\centering
\caption{Complete online pipeline for unseen images, including depth latency and inference memory.}
\label{tab:supp_online_pipeline}
\setlength{\tabcolsep}{6pt}
\begin{tabularx}{\textwidth}{>{\raggedright\arraybackslash}X*{5}{>{\centering\arraybackslash}X}}
\toprule
\rowcolor[HTML]{F2F2F2}
Estimator & Depth (ms) & E2E (ms) & P95 (ms) & Alloc. (GB) & Reserv. (GB) \\
\midrule
DA-V2-Small & 10.65 & 166.09 & 194.39 & 4.97 & 5.58 \\
DA-V2-Base & 18.17 & 168.03 & 183.44 & 5.24 & 6.16 \\
DA-V2-Large & 40.53 & 192.34 & 229.26 & 6.12 & 6.79 \\
\bottomrule
\end{tabularx}
\end{table*}

\begin{table*}[!t]
    \centering
    \settablefont
    \setlength{\tabcolsep}{40pt}
    \begin{minipage}{0.475\textwidth}
        \centering
        \caption{VFM initialization ablation on A-150.}
        \label{tab:vfm_pretraining}
        \vspace{-2em}
        \begin{tabular}[t]{lc}
            \toprule
            \rowcolor[HTML]{F2F2F2}
            VFM pre-trained weights & A-150 \\
            \midrule
            BEiT \cite{bao2022beit} & 35.2 \\
            \rowcolor{resultpurple}
            DINOv2 \cite{oquab2023dinov2} & \textbf{35.3} \\
            \bottomrule
        \end{tabular}
    \end{minipage}
    \hfill
    \begin{minipage}{0.49\textwidth}
        \centering
        \setlength{\tabcolsep}{9.2pt}
        \caption{VLM scale ablation across five benchmarks.}
        \vspace{-2em}
        \label{tab:supp_vlm_scale}
        \begin{tabular}[t]{lccccc}
            \toprule
            \rowcolor[HTML]{F2F2F2}
            VLM & A-847 & PC-459 & A-150 & PC-59 & PAS-20 \\
            \midrule
       
            ConvNeXt-B & 13.5 & 19.0 & 35.3 & 58.9 & \textbf{95.9} \\
            ConvNeXt-L & \textbf{15.5} & \textbf{21.2} & \textbf{36.2} & \textbf{59.6} & 95.4 \\
            \bottomrule
        \end{tabular}
    \end{minipage}
\end{table*}

Table~\ref{tab:supp_module_parameters} separates the original MAFT+ components from the additional \ourmethod components. Under the actual single-text-encoder configuration, the complete model contains 385.56M parameters and 207.14M trainable parameters, excluding the teacher model. The additional trainable parameters mainly arise from the Depth SPM and GCA$^2$; the deployment cost of GCA$^2$ is driven by the VFM and interaction between VFM tokens and multi-scale CLIP features.

For a fixed image collection, such as a training set, benchmark, repeated evaluation set, or archival batch, depth can be generated once and cached. This setting measures the segmentation core when RGB-D input is already available. For a previously unseen online image, however, depth estimation is indispensable. We therefore measure the complete online pipeline using Depth Anything V2 Small, Base, and Large, as reported in Table~\ref{tab:supp_online_pipeline}. The end-to-end timing includes depth inference and \ourmethod segmentation.

The isolated large-estimator measurement used during the initial efficiency audit is 13.38 FPS, 1.87 GB peak inference memory, and 74.58 ms latency. Because it was measured separately from the complete online protocol above, we report it only as an isolated depth-generation measurement and do not combine it arithmetically with the end-to-end table. For online deployment, the Small or Base estimator and a lower segmentation resolution provide more practical latency-memory trade-offs.

\begin{table*}[t]
\begin{minipage}[t]{0.48\textwidth}
\vspace{0pt}
\centering
\settablefont
\captionof{table}{Text-side controls for G$^2$TEC on A-150.}
\label{tab:supp_text_control}
\begin{tabularx}{\linewidth}{>{\raggedright\arraybackslash}Xlc}
\toprule
\rowcolor[HTML]{F2F2F2}
Control & Input & A-150 \\
\midrule
Static context, frozen CLIP & -- & 31.6 \\
Dynamic bias & RGB & 33.4 \\
Dynamic token & RGB & 34.1 \\
Dynamic bias & RGB-D & 34.7 \\
\rowcolor{resultpurple}
Dynamic token, G$^2$TEC & RGB-D & \textbf{34.9} \\
\bottomrule
\end{tabularx}
\end{minipage}
\hfill
\begin{minipage}[t]{0.48\textwidth}
\vspace{0pt}
\centering
\settablefont
\captionof{table}{Visual-side controls for GCA$^2$ on A-150.}
\label{tab:supp_visual_control}
\begin{tabularx}{\linewidth}{>{\raggedright\arraybackslash}Xlc}
\toprule
\rowcolor[HTML]{F2F2F2}
Control & Input & A-150 \\
\midrule
No geometric-consistency bias & RGB & 33.6 \\
Frozen VFM & RGB & 33.1 \\
VFM + interactor & RGB & 34.0 \\
VFM + bias & RGB-D & 34.2 \\
\rowcolor{resultpurple}
VFM + bias + interactor, GCA$^2$ & RGB-D & \textbf{34.8} \\
\bottomrule
\end{tabularx}
\end{minipage}
\end{table*}

\begin{table}[t]
    \vspace{-0.8em}
    \centering
    \settablefont
    \setlength{\tabcolsep}{15pt}
    \caption{Input resolution ablation.}
    \label{tab:supp_resolution}
    \begin{tabular}{lccc}
        \toprule
        \rowcolor[HTML]{F2F2F2}
        Resolution & A-150 & Memory (GB) & FPS \\
        \midrule
        $320\times320$ & 34.9 & 3.19 & 13.29 \\
        $384\times384$ & 35.0 & 3.46 & 19.77 \\
        $512\times512$ & 35.1 & 4.15 & 7.63 \\
        \rowcolor{resultpurple}
        $640\times640$ & \textbf{35.3} & 5.04 & 4.70 \\
        \bottomrule
    \end{tabular}
    \vspace{-0.7em}
\end{table}

\subsection{VLM Backbones, VFM Initialization, and Input Resolution}
\label{sec:supp_vfm_pretraining}

To investigate the influence of VFM initialization, we compare DINOv2 \cite{oquab2023dinov2} and BEiT \cite{bao2022beit} pre-trained weights while keeping the ViT-B/16 VFM architecture, model configuration, training schedule, and evaluation protocol unchanged. As reported in Table~\ref{tab:vfm_pretraining}, the DINOv2 initialization achieves 35.3\% mIoU on A-150 \cite{zhou2019semantic}, while the BEiT initialization obtains 35.2\% mIoU. The marginal difference of 0.1\% demonstrates that \ourmethod is insensitive to the choice of VFM pre-trained weights and that its performance gains do not depend on a specific VFM initialization. We therefore adopt DINOv2 pre-trained weights as the default setting in the main experiments.

\label{sec:supp_scale_resolution}

As shown in Table~\ref{tab:supp_vlm_scale}, the complete model remains effective with both ConvNeXt-B and ConvNeXt-L VLMs. Table~\ref{tab:vfm_pretraining} further shows that replacing DINOv2 initialization with BEiT changes A-150 by only 0.1 mIoU, indicating limited dependence on a particular VFM initialization.

Table~\ref{tab:supp_resolution} shows that when only input resolution changes, accuracy increases gradually while memory and latency increase more sharply. This provides practical operating points for resource-constrained deployment.

\subsection{Isolating Geometric Cues from Additional Feature Capacity}
\label{sec:supp_capacity_control}

We first isolate the effect of aligned depth from the additional feature capacity introduced by the VFM stream. The text-side and visual-side controls in Tables~\ref{tab:supp_text_control} and~\ref{tab:supp_visual_control} progressively add RGB features and aligned depth while preserving the corresponding architecture.

On the text side, adding the RGB feature stream improves the static-context result from 31.6 to 34.1, and aligned depth further improves it to 34.9. On the visual side, the frozen VFM alone obtains only 33.1, while RGB feature interaction reaches 34.0 and the complete depth-consistency design reaches 34.8. Thus, additional pretrained features provide some benefit, but feature capacity alone is insufficient; the strongest results require aligned depth and its geometric-consistency modeling.

\subsection{Statistical Stability of Component Contributions}
\label{sec:supp_stat_significance}
To rigorously evaluate the statistical significance of our architectural contributions, we report extended component-wise ablation results across five independent training runs with different random seeds in Table~\ref{tab:component_supp}. For each configuration, the primary value denotes the \textit{mean} mIoU, while the blue subscript indicates the corresponding \textit{standard deviation}, capturing natural variability from network initialization and data loader shuffling.

As shown in Table~\ref{tab:component_supp}, G$^2$TEC, GCA$^2$, and CPMR individually improve A-150 mIoU over the baseline by 1.31, 1.19, and 1.38 points, respectively—each substantially exceeding the run-to-run standard deviations (ranging from $\pm 0.06$ to $\pm 0.18$ across all datasets). Progressively combining these modules yields consistent gains, and the complete \ourmethod framework improves A-150 from $33.63\pm0.15$ to $35.27\pm0.10$ (+1.64 mIoU), achieving both the highest mean performance and the lowest variance across all benchmarks. This confirms that the observed improvements are statistically significant and robust rather than artifacts of random variation.

\begin{table}[t]
\centering
\caption{Component-wise ablation study with mean and standard deviation across five random seeds.}
\label{tab:component_supp}
\setlength{\tabcolsep}{6pt}
\begin{tabular}{cccccc}
\toprule
\rowcolor[HTML]{F2F2F2}
G$^2$TEC & GCA$^2$ & CPMR & A-847 & A-150 & PAS-20 \\
\midrule
 &  &  & 13.20$_{\textcolor{blue}{\pm 0.12}}$ & 33.63$_{\textcolor{blue}{\pm 0.15}}$ & 93.93$_{\textcolor{blue}{\pm 0.18}}$ \\
\checkmark &  &  & 13.33$_{\textcolor{blue}{\pm 0.09}}$ & 34.94$_{\textcolor{blue}{\pm 0.14}}$ & 95.39$_{\textcolor{blue}{\pm 0.11}}$ \\
 & \checkmark &  & 13.24$_{\textcolor{blue}{\pm 0.18}}$ & 34.82$_{\textcolor{blue}{\pm 0.12}}$ & 95.03$_{\textcolor{blue}{\pm 0.15}}$ \\
 &  & \checkmark & 13.36$_{\textcolor{blue}{\pm 0.11}}$ & 35.01$_{\textcolor{blue}{\pm 0.16}}$ & 95.52$_{\textcolor{blue}{\pm 0.08}}$ \\
\checkmark & \checkmark &  & 13.29$_{\textcolor{blue}{\pm 0.14}}$ & 34.98$_{\textcolor{blue}{\pm 0.10}}$ & 95.45$_{\textcolor{blue}{\pm 0.13}}$ \\
\checkmark &  & \checkmark & 13.47$_{\textcolor{blue}{\pm 0.09}}$ & 35.09$_{\textcolor{blue}{\pm 0.12}}$ & 95.68$_{\textcolor{blue}{\pm 0.07}}$ \\
 & \checkmark & \checkmark & 13.38$_{\textcolor{blue}{\pm 0.16}}$ & 35.03$_{\textcolor{blue}{\pm 0.14}}$ & 95.57$_{\textcolor{blue}{\pm 0.11}}$ \\
\midrule
\rowcolor{resultpurple}
\checkmark & \checkmark & \checkmark & \textbf{13.54}$_{\textcolor{blue}{\pm 0.08}}$ & \textbf{35.27}$_{\textcolor{blue}{\pm 0.10}}$ & \textbf{95.92}$_{\textcolor{blue}{\pm 0.06}}$ \\
\bottomrule
\end{tabular}
\end{table}

\subsection{Architectural Generalization and Recent Comparisons}
\label{sec:supp_generalization}

Table~\ref{tab:supp_rgbd_comparison} summarizes the architectural distinction from representative depth-aware and RGB-X segmentation frameworks. Existing methods primarily fuse visual modalities for task-specific or fixed-label prediction. \ourmethod instead preserves pretrained image-text alignment and applies depth at the text-context, regional-interaction, and query-mask-pooling levels for zero-shot transfer.

\begin{table*}[t]
\centering
\caption{Architectural comparison with representative depth-aware segmentation methods.}
\label{tab:supp_rgbd_comparison}
\setlength{\tabcolsep}{3.5pt}
\renewcommand{\arraystretch}{1.1}
\begin{tabularx}{\textwidth}{>{\raggedright\arraybackslash}p{0.14\textwidth}>{\raggedright\arraybackslash}p{0.15\textwidth}>{\raggedright\arraybackslash}p{0.10\textwidth}>{\raggedright\arraybackslash}X>{\raggedright\arraybackslash}X>{\raggedright\arraybackslash}p{0.13\textwidth}}
\toprule
\rowcolor[HTML]{F2F2F2}
Method & Task & Input & Fusion target & Text treatment & Generalization \\
\midrule
ESANet \scriptsize\clgray{[ICRA'21]} \cite{seichter2021efficient} & Closed-set segmentation & RGB-D & Encoder/decoder features & None & Fixed labels \\
TokenFusion \scriptsize\clgray{[CVPR'22]} \cite{wang2022multimodal} & Multimodal dense prediction & RGB-X & Transformer tokens & None & Task-specific \\
CMX \scriptsize\clgray{[T-ITS'23]} \cite{zhang2023cmx} & Closed-set segmentation & RGB-X & Cross-modal exchange & None & Fixed labels \\
DFormer \scriptsize\clgray{[ICLR'24]} \cite{yin2024dformer} & Closed-set segmentation & RGB-D & Depth-aware visual features & None & Fixed labels \\
\rowcolor{resultpurple}
\ourmethod & Open-vocabulary segmentation & RGB-D + text & Text, regions, mask pooling & Gated CLIP calibration & Zero-shot transfer \\
\bottomrule
\end{tabularx}
\end{table*}

Table~\ref{tab:supp_recent_comparison} compares recent representative methods under Base and Large configurations. The Base \ourmethod provides the strongest A-150 and PAS-20 results in this comparison while using 18.0\% of CAT-Seg's FLOPs. Under the Large configuration, \ourmethod trails CAT-Seg and DEDOS, showing that the advantage is not uniform across model scales.
\begin{table*}[t]
\centering
\caption{Accuracy and computational cost comparison with recent OVS methods.}
\label{tab:supp_recent_comparison}
\setlength{\tabcolsep}{17pt}
\begin{tabular}{llcccccc}
\toprule
\rowcolor[HTML]{F2F2F2}
Scale & Method & A-847 & PC-459 & A-150 & PC-59 & PAS-20 & FLOPs (G) \\
\midrule
Base & CAT-Seg \scriptsize\clgray{[CVPR'24]} \cite{cho2024cat} & 12.0 & 19.0 & 31.8 & 57.5 & 94.6 & 1073.41 \\
Base & CorrCLIP \scriptsize\clgray{[ICCV'25]} \cite{corrclip2025} & -- & -- & 24.6 & -- & 87.8 & 366.35 \\
Base & DEDOS \scriptsize\clgray{[ICCV'25]} \cite{dedos2025} & -- & -- & 33.7 & -- & 95.7 & \textbf{163.59} \\
\rowcolor{resultpurple}
Base & \ourmethod & \textbf{13.5} & \textbf{19.0} & \textbf{35.3} & \textbf{58.9} & \textbf{95.9} & 193.19 \\
\midrule
Large & CAT-Seg \scriptsize\clgray{[CVPR'24]} \cite{cho2024cat} & 16.0 & 23.8 & 37.9 & 63.3 & 97.0 & 1976.40 \\
Large & CorrCLIP \scriptsize\clgray{[ICCV'25]} \cite{corrclip2025} & -- & -- & 26.9 & -- & 90.8 & 564.89 \\
Large & DEDOS \scriptsize\clgray{[ICCV'25]} \cite{dedos2025} & -- & -- & \textbf{39.4} & -- & \textbf{97.6} & \textbf{487.33} \\
\rowcolor{resultpurple}
Large & \ourmethod & 15.5 & 21.2 & 36.2 & 59.6 & 95.4 & 851.37 \\
\bottomrule
\end{tabular}
\end{table*}

Traditional depth-guided segmentation mainly fuses RGB-D visual features within a fixed label space. In contrast, \ourmethod addresses open-vocabulary segmentation and preserves pretrained image-text alignment while applying geometry to text context, regional interaction, and query-mask pooling. Its novelty is therefore multi-level depth-guided semantic anchoring for OVS rather than the use of depth alone.

\subsection{Extended State-of-the-Art Comparisons}
\label{sec:supp_extended_sota}

Constrained by the page limit of the main manuscript, we provide a more exhaustive quantitative comparison with recent state-of-the-art (SoTA) open-vocabulary segmentation methods in Table~\ref{tab:full_sota}. Methods not included in the compact main-text benchmark table, including SCAN, CAT-Seg, CorrCLIP, and DEDOS, are reported either in this complete table or in the focused recent-method comparison in Table~\ref{tab:supp_recent_comparison}. This extended evaluation incorporates a broader spectrum of baselines across different VLMs (Base and Large configurations). As quantitatively demonstrated in the table, our proposed \ourmethod with a Base-level backbone achieves the best results on four of the five benchmarks in Table \ref{tab:full_sota}, while remaining competitive on PAS-20. Under the Large configuration, \ourmethod improves over its direct MAFT+ baseline but trails dense cost aggregation and diffusion-distillation methods on several datasets. These findings support strong generalization while avoiding a uniform state-of-the-art claim across model scales.

\begin{table*}[t]
\centering
\caption{Complete comparisons with state-of-the-art methods across multiple benchmarks. ``LN'' denotes the Localized Narratives dataset \cite{ponttuset2020connecting}.}
\label{tab:full_sota}
\setlength{\tabcolsep}{4pt}
\renewcommand{\arraystretch}{1.08}
\resizebox{\textwidth}{!}{%
\begin{tabular}{llccccccc}
\toprule
\rowcolor[HTML]{F2F2F2}
Model & Venue & VLM & Training Dataset & A-847 & PC-459 & A-150 & PC-59 & PAS-20 \\
\midrule
SPNet \cite{xian2019semantic} & \scriptsize\clgray{[CVPR'19]} & -- & PASCAL VOC & -- & -- & -- & 24.3 & 18.3 \\
ZS3Net \cite{bucher2019zero} & \scriptsize\clgray{[NeurIPS'19]} & -- & PASCAL VOC & -- & -- & -- & 19.4 & 38.3 \\
LSeg \cite{li2022language} & \scriptsize\clgray{[ICLR'22]} & ViT-B & PASCAL VOC-15 & -- & -- & -- & -- & 47.4 \\
LSeg+ \cite{ghiasi2022scaling} & \scriptsize\clgray{[ECCV'22]} & ALIGN & COCO-Stuff & 2.5 & 5.2 & 13.0 & 36.0 & -- \\
ZegFormer \cite{ding2022decoupling} & \scriptsize\clgray{[CVPR'22]} & ViT-B & COCO-Stuff-156 & 4.9 & 9.1 & 16.9 & 42.8 & 86.2 \\
ZegFormer$\dagger$ \cite{ding2022decoupling} & \scriptsize\clgray{[CVPR'22]} & ViT-B & COCO-Stuff-156 & 5.6 & 10.4 & 18.0 & 45.5 & 89.5 \\
ZSseg \cite{xu2022simple} & \scriptsize\clgray{[ECCV'22]} & ViT-B & COCO-Stuff & 7.0 & -- & 20.5 & 47.7 & 88.4 \\
OpenSeg \cite{ghiasi2022scaling} & \scriptsize\clgray{[ECCV'22]} & ALIGN & COCO Panoptic+LN & 4.4 & 7.9 & 17.5 & 40.1 & -- \\
OVSeg \cite{liang2023open} & \scriptsize\clgray{[CVPR'23]} & ViT-B & COCO-Stuff+COCO Captions & 7.1 & 11.0 & 24.8 & 53.3 & 92.6 \\
ZegCLIP \cite{zhou2023zegclip} & \scriptsize\clgray{[CVPR'23]} & ViT-B & COCO-Stuff-156 & -- & -- & -- & 41.2 & 93.6 \\
SAN \cite{xu2023side} & \scriptsize\clgray{[CVPR'23]} & ViT-B & COCO-Stuff & 10.1 & 12.6 & 27.5 & 53.8 & 94.0 \\
DeOP \cite{han2023open} & \scriptsize\clgray{[ICCV'23]} & ViT-B & COCO-Stuff & 7.1 & 9.4 & 22.9 & 48.8 & 91.7 \\
SCAN \cite{liu2024open} & \scriptsize\clgray{[CVPR'24]} & ViT-B & COCO-Stuff & 10.8 & 13.2 & 30.8 & 58.4 & \textbf{97.0} \\
SED \cite{xie2024sed} & \scriptsize\clgray{[CVPR'24]} & ViT-B & COCO-Stuff & 11.4 & 18.6 & 31.6 & 57.3 & 94.4 \\
EBSeg \cite{shan2024open} & \scriptsize\clgray{[CVPR'24]} & ViT-B & COCO-Stuff & 11.1 & 17.3 & 30.0 & 56.7 & 94.6 \\
EOV-Seg (S) \cite{niu2025eov} & \scriptsize\clgray{[AAAI'25]} & ResNet50 & COCO Panoptic & 6.6 & 11.5 & 21.9 & 46.0 & 87.2 \\
EOV-Seg (M) \cite{niu2025eov} & \scriptsize\clgray{[AAAI'25]} & ResNet50x4 & COCO Panoptic & 7.8 & 12.2 & 25.5 & 51.8 & 91.2 \\
ELSE-Net \cite{zhao2025excluding} & \scriptsize\clgray{[AAAI'25]} & ViT-B & COCO-Stuff & 10.3 & -- & 27.9 & 54.3 & 95.1 \\
OPMapper \cite{wangopmapper} & \scriptsize\clgray{[NeurIPS'25]} & ViT-B & COCO-Stuff & -- & -- & 31.3 & 56.2 & 94.0 \\
\midrule
\rowcolor{resultpurple}
\ourmethod, Ours & \scriptsize\clgray{[Ours]} & ConvNeXt-B & COCO-Stuff & \textbf{13.5} & \textbf{19.0} & \textbf{35.3} & \textbf{58.9} & 95.9 \\
\midrule
LSeg \cite{li2022language} & \scriptsize\clgray{[ICLR'22]} & ViT-L & PASCAL VOC-15 & -- & -- & -- & -- & 52.3 \\
OpenSeg \cite{ghiasi2022scaling} & \scriptsize\clgray{[ECCV'22]} & ALIGN & COCO Panoptic+LN & 8.1 & 11.5 & 26.4 & 44.8 & -- \\
OVSeg \cite{liang2023open} & \scriptsize\clgray{[CVPR'23]} & ViT-L & COCO-Stuff+COCO Captions & 9.0 & 12.4 & 29.6 & 55.7 & 94.5 \\
ODISE \cite{xu2023open} & \scriptsize\clgray{[CVPR'23]} & ViT-L & COCO-Stuff & 11.1 & 14.5 & 29.9 & 57.3 & -- \\
FC-CLIP \cite{yu2023convolutions} & \scriptsize\clgray{[NeurIPS'23]} & ConvNeXt-L & COCO Panoptic & 14.8 & 18.2 & 34.1 & 58.4 & 95.4 \\
SAN \cite{xu2023side} & \scriptsize\clgray{[CVPR'23]} & ViT-L & COCO-Stuff & 12.4 & 15.7 & 32.1 & 57.7 & 94.6 \\
MAFT \cite{jiao2023learning} & \scriptsize\clgray{[NeurIPS'23]} & ViT-L & COCO-Stuff & 12.7 & 16.2 & 33.0 & 59.0 & 92.1 \\
MAFT+ \cite{jiao2024collaborative} & \scriptsize\clgray{[ECCV'24]} & ConvNeXt-L & COCO-Stuff & 15.1 & \textbf{21.6} & 36.1 & 59.4 & \textbf{96.5} \\
EOV-Seg (L) \cite{niu2025eov} & \scriptsize\clgray{[AAAI'25]} & ConvNeXt-L & COCO Panoptic & 12.8 & 16.8 & 32.1 & 56.9 & 94.8 \\
\midrule
\rowcolor{resultpurple}
\ourmethod, Ours & \scriptsize\clgray{[Ours]} & ConvNeXt-L & COCO-Stuff & \textbf{15.5} & 21.2 & \textbf{36.2} & \textbf{59.6} & 95.4 \\
\bottomrule
\end{tabular}%
}
\end{table*}

In the following, we provide a concise summary of the compared open-vocabulary segmentation methods.

\textbf{SPNet} \cite{xian2019semantic} addresses zero-shot and few-shot semantic segmentation by incorporating class-level semantic information into a segmentation network end-to-end to transfer knowledge from seen to novel classes.

\textbf{ZS3Net} \cite{bucher2019zero} introduces zero-shot semantic segmentation and combines a deep visual segmentation model with semantic word embeddings to generate visual representations for pixel-level zero-shot classification.

\textbf{LSeg} \cite{li2022language} aligns pixel-level visual embeddings with text-encoder label embeddings via contrastive learning so the model can generalize to unseen categories at test time without additional training samples.

\textbf{LSeg+} \cite{ghiasi2022scaling} organizes images into regions guided by arbitrary text and aligns caption words with predicted masks to improve scalability and open-vocabulary grouping.

\textbf{ZegFormer} \cite{ding2022decoupling} decouples zero-shot semantic segmentation into class-agnostic region grouping and segment-level zero-shot classification to leverage vision-language models such as CLIP.

\textbf{ZSseg} \cite{xu2022simple} adopts a two-stage pipeline that first extracts class-agnostic mask proposals and then classifies masked image crops using a pretrained CLIP model.

\textbf{OpenSeg} \cite{ghiasi2022scaling} learns mask proposals and aligns them with words in image captions prior to semantic matching for scalable open-vocabulary segmentation.

\textbf{OVSeg} \cite{liang2023open} fine-tunes CLIP on masked image regions with corresponding text descriptions and introduces mask prompt tuning to mitigate CLIP's drop on masked crops.

\textbf{ZegCLIP} \cite{zhou2023zegclip} extends image-level CLIP predictions to pixel-level open-vocabulary segmentation in a single stage while mitigating overfitting to seen classes and improving inference speed.

\textbf{SAN} \cite{xu2023side} attaches a lightweight side adapter network to a frozen CLIP backbone to predict mask proposals and attention biases end-to-end.

\textbf{SED} \cite{xie2024sed} uses a hierarchical encoder-decoder to form pixel-level image-text cost maps and adds a category early-rejection mechanism in the decoder to speed up inference.

\textbf{EBSeg} \cite{shan2024open} uses an Adaptively Balanced Decoder and Semantic Structure Consistency loss to balance seen and novel classes while incorporating a frozen SAM encoder for spatial detail.

\textbf{CAT-Seg} \cite{cho2024cat} adapts vision-language models by aggregating cost volumes between image and text embeddings for both seen and unseen categories.

\textbf{EOV-Seg} \cite{niu2025eov} provides a single-stage open-vocabulary panoptic segmentation framework with Vocabulary-Aware Selection and Two-way Dynamic Embedding Experts for fast inference.

\textbf{ELSE-Net} \cite{zhao2025excluding} narrows candidate categories by combining inclusion probabilities from a general block with exclusion probabilities from CLIPN to reduce misclassification.

\textbf{BBN} \cite{10684834} purifies noisy text embeddings via optimal transport and fuses clean textual cues into visual representations to bridge pretraining and segmentation.

\textbf{ODISE} \cite{xu2023open} leverages frozen internal representations from both text-image diffusion models and discriminative CLIP models for open-vocabulary panoptic segmentation.

\textbf{FC-CLIP} \cite{yu2023convolutions} uses a shared frozen convolutional CLIP backbone as both mask generator and open-vocabulary classifier within a single-stage pipeline.

\subsection{Per-Category Confusion Analysis}
\label{sec:supp_category_groups}

\begin{figure*}[t]
    \centering
    \includegraphics[width=0.8\textwidth]{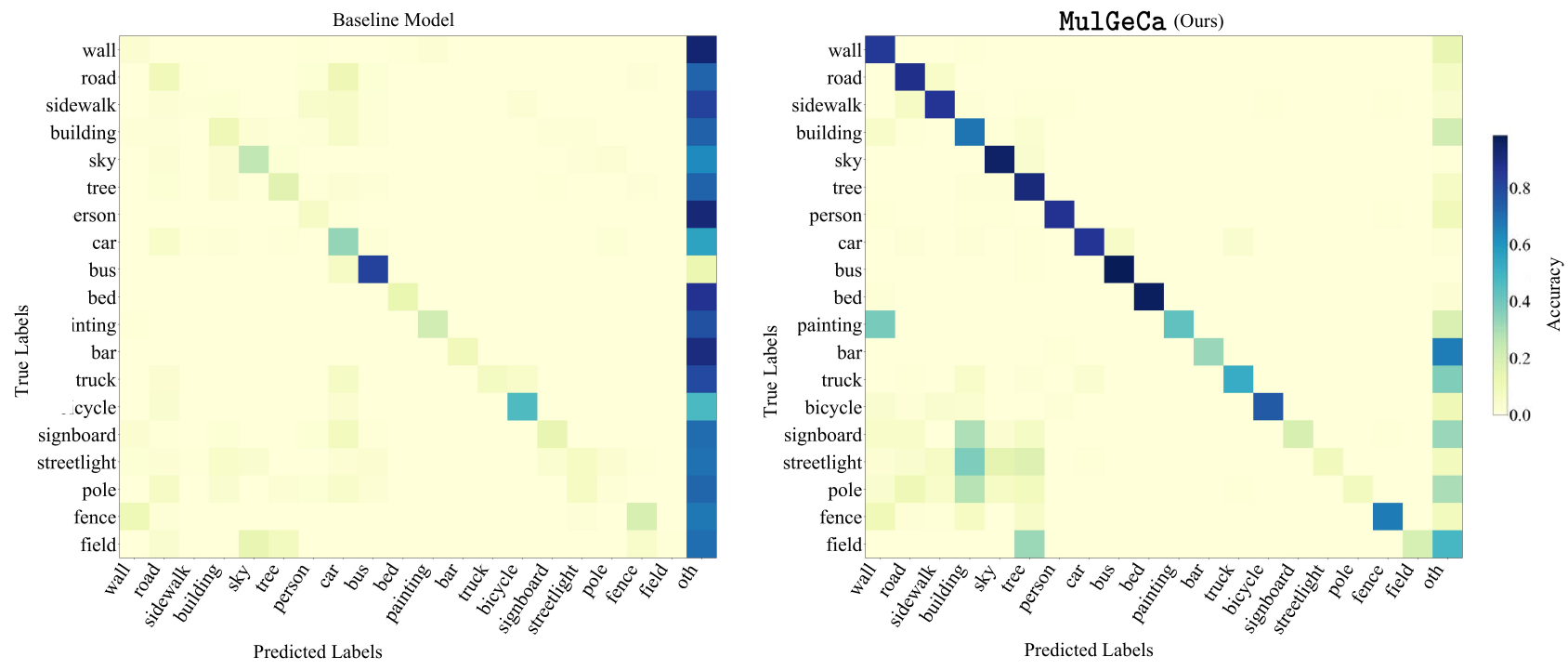}
    \caption{Normalized confusion matrices for the baseline and \ourmethod on A-150 \cite{zhou2019semantic}.}
    \label{fig:confusion_matrix}
\end{figure*}

To further analyze the effectiveness of \ourmethod at a per-category level, we visualize the normalized confusion matrices in Fig. \ref{fig:confusion_matrix}. The baseline model suffers from severe background interference, where a substantial portion of foreground pixels are misclassified into the ``\textit{oth}'' category denoting others. This results in a faded diagonal response, particularly for challenging categories such as ``\textit{pole}'', ``\textit{fence}'', and ``\textit{signboard}''. 

In contrast, our proposed \ourmethod demonstrates a significantly sharper diagonal, indicating a substantial improvement in per-category precision. By effectively infusing fine-grained spatial geometric knowledge, \ourmethod suppresses the background noise that previously dominated the baseline's predictions. Notably, challenging categories that were almost entirely neglected by the baseline, such as ``\textit{fence}'' and ``\textit{painting}'', now exhibit distinct and accurate diagonal squares. This improvement confirms that anchoring semantic features within a geometric context prevents the model from over-relying on the background class and enhances its ability to distinguish small or visually similar entities.

\subsection{Detailed Results of the Ablation Study on Meta-Net Architecture}
\label{sec:supp_metanet_ablation}

\begin{figure}[t]
  \centering
  \includegraphics[width=\columnwidth]{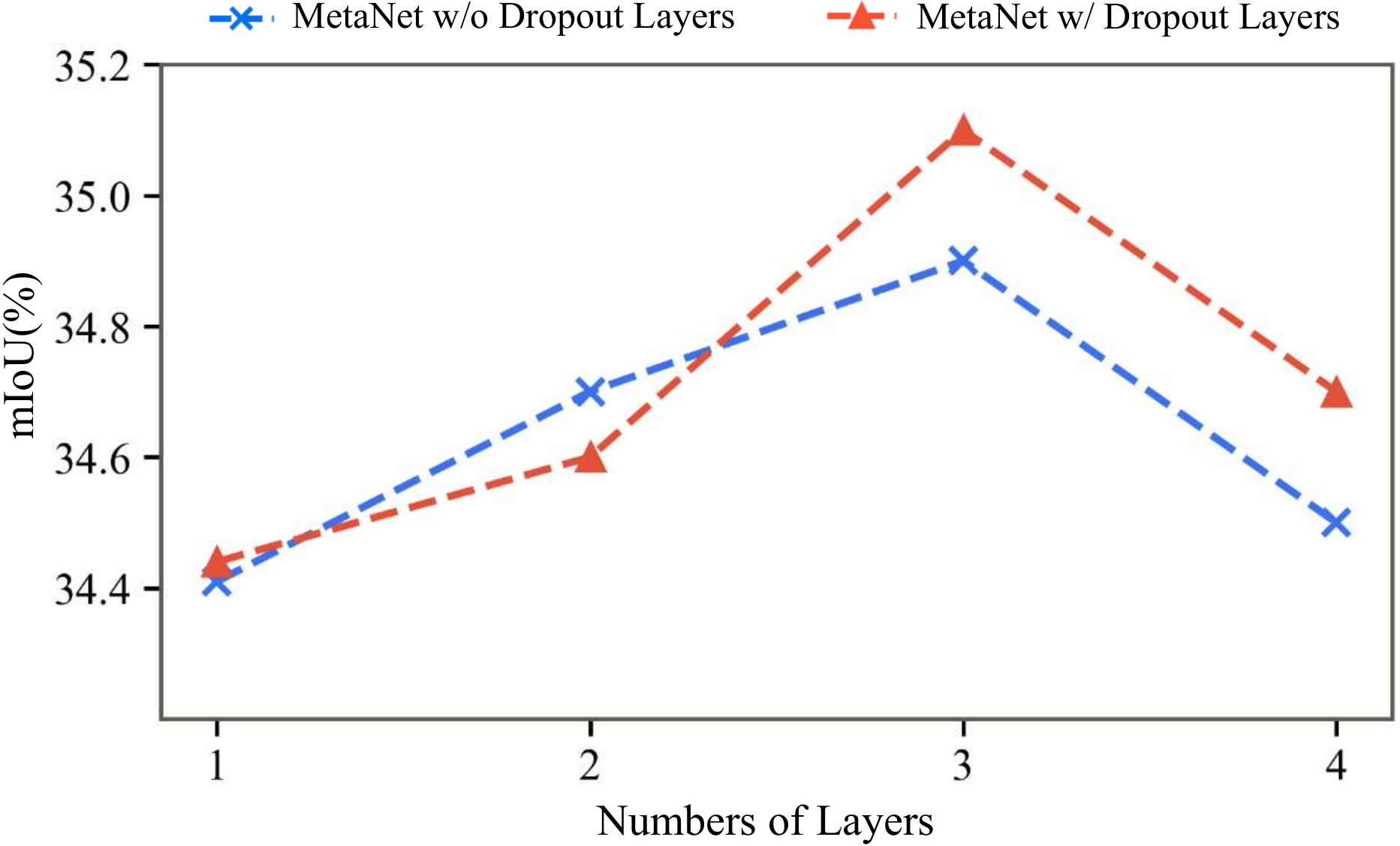}
  \caption{Meta-Net architecture ablation on A-150 \cite{zhou2019semantic}. The three-layer MLP with dropout yields the best result.}
  \label{fig:mlp}
\end{figure}

In this section, we present an in-depth exploration of the architectural design of the Meta-Net within the G$^2$TEC module. The Meta-Net is responsible for projecting the global geometric prior from the vision backbone into a sample-specific continuous prompt shift. To identify the optimal configuration, we conduct ablation experiments on the A-150 \cite{zhou2019semantic} dataset, varying the number of multilayer perceptron layers, abbreviated as MLP layers, from one to four and investigating the impact of dropout regularization.

As illustrated in Fig. \ref{fig:mlp}, increasing the network depth from one to three layers yields a steady improvement in mIoU. This trend indicates that a sufficiently deep architecture is required to capture the complex non-linear mapping between low-dimensional geometric statistics and the high-dimensional textual semantic space. However, further extending the network to four layers leads to a noticeable performance degradation, with a mIoU dropping to 34.5\% without Dropout and 34.7\% with dropout, which can be attributed to overfitting and optimization challenges associated with excessive parameters in the prompt generation pathway.

Furthermore, the integration of dropout layers proves to be highly effective in mitigating this overfitting tendency, particularly in deeper configurations. While the performance gap is marginal at shallower depths, the model with a three-layer MLP equipped with dropout achieves the superior performance of 35.1\% in terms of mIoU, outperforming its non-dropout designs. Consequently, we select the three-layer MLP with dropout as our default Meta-Net architecture to achieve the optimal balance between representation capacity and generalization robustness.

\subsection{Hyperparameter Sensitivity and Optimization Complexity}

In this section, we provide an in-depth exploration of the key hyper-parameters of the GCA$^2$ module that control the intensity of the geometric-consistency bias. Specifically, the affinity matrix $\boldsymbol{A}$ represents the spatial-geometric similarity derived from depth discrepancies, and the resulting geometric-consistency bias $\boldsymbol{B}$ constrains the attention mechanism. To stabilize the log operation and prevent the geometric-consistency bias from inducing numerical instability or dominating the weights within the attention mechanism, we constrain the elements of the affinity matrix $\boldsymbol{A}$ and the values of $\boldsymbol{B}$ within the ranges of $[0.05, 1.0]$ and $[-8.0, 0.0]$, respectively. 

We validate the effectiveness of these boundary values through comprehensive ablation experiments. As presented in Table \ref{tab:A_ablation}, we fix the upper bound $A_{\text{max}}$ at 1.0 and evaluate various lower bounds for $A_{\text{min}}$. The results indicate that $A_{\text{min}} = 0.05$ effectively maintains the validity of the geometric constraints while avoiding the computational fluctuations associated with extremely small weights. 

Furthermore, Table \ref{tab:B_ablation} evaluates coupled log-space bounds. For each $\log_{\text{min}}$, the affinity floor is set consistently to $\exp(\log_{\text{min}})$ before applying the outer clamp $[\log_{\text{min}},0]$. This coupling is necessary because, if the affinity floor were fixed at 0.05, lower outer bounds below $\log(0.05)$ would be inactive. The coupled sweep shows that overly broad suppression, \eg, -12.0, may over-attenuate semantic correlations in distant regions, whereas -6.0 does not sufficiently eliminate geometric mismatches. We therefore use -8.0 as the coupled log-space lower bound in this sensitivity study.

\begin{table*}[t]
\centering
\settablefont
\begin{minipage}[t]{0.49\textwidth}
\centering
\caption{Affinity-range ablation for geometric constraints. The upper bound $A_{\text{max}}$ is fixed at 1.0.}
\label{tab:A_ablation}
\setlength{\tabcolsep}{8pt}
\begin{tabularx}{\linewidth}{*{4}{>{\centering\arraybackslash}X}}
\toprule[1pt]
\rowcolor[HTML]{F2F2F2}
$A_{\text{min}}$ & PC-459 & A-150 & PC-59 \\
\hline\hline
1e-4 & 14.61 & 34.91 & 58.65 \\
1e-3 & 14.45 & 35.04 & 58.70 \\
0.01 & 14.58 & 34.87 & 58.75 \\
\rowcolor{resultpurple}
0.05 & \textbf{14.96} & 35.05 & \textbf{58.77} \\
0.1 & 14.55 & \textbf{35.17} & 58.73 \\
\bottomrule[1pt]
\end{tabularx}
\end{minipage}\hfill
\begin{minipage}[t]{0.49\textwidth}
\centering
\caption{Coupled depth-bias log-space-bound ablation. For each lower bound, the affinity floor is $\exp(\log_{\text{min}})$ and the upper bound is 0.0.}
\label{tab:B_ablation}
\setlength{\tabcolsep}{8pt}
\begin{tabularx}{\linewidth}{*{4}{>{\centering\arraybackslash}X}}
\toprule[1pt]
\rowcolor[HTML]{F2F2F2}
$\log_{\text{min}}$ & PC-459 & A-150 & PAS-20 \\
\hline\hline
-6 & 14.50 & 34.91 & 95.80 \\
\rowcolor{resultpurple}
-8 & \textbf{14.67} & \textbf{35.03} & \textbf{95.83} \\
-10 & 14.63 & 34.98 & 95.68 \\
-12 & 14.53 & 34.86 & 95.57 \\
\bottomrule[1pt]
\end{tabularx}
\end{minipage}
\end{table*}

\label{sec:supp_hyperparameters}

The GCA$^2$ parameters $\sigma_b$, $\phi$, and $\gamma$ are learned jointly through backpropagation and do not require manual per-dataset adjustment. The principal fixed hyperparameters are the scale factor $w$, affinity clamp range $[0.05,1.0]$, bias clamp range $[-8.0,0.0]$, and the depth and dropout of the G$^2$TEC Meta-Net. The same settings are shared across all datasets without per-dataset search. Meta-Net depth and dropout are ablated in Fig.~\ref{fig:mlp}, while the affinity and bias clamp ranges are analyzed in Tables~\ref{tab:A_ablation} and~\ref{tab:B_ablation}. All three modules are trained jointly and require neither multi-stage pretraining nor independent optimization.
\subsection{Grounding-Based Comparison and Generalized Zero-Shot Evaluation}
\label{sec:supp_grounding_gzsl}

The extended state-of-the-art table already includes ODISE \cite{xu2023open}, a representative diffusion-based OVS method that uses frozen text-to-image diffusion representations. We additionally consider grounding-based features below.

\begin{table}[t]
\centering
\caption{Grounding DINO \cite{liu2023groundingdino} comparison on A-150.}
\label{tab:supp_grounding}
\setlength{\tabcolsep}{25pt}
\begin{tabular}{lc}
\toprule
\rowcolor[HTML]{F2F2F2}
Method & A-150 \\
\midrule
Grounding DINO + segmentation head & 33.2 \\
\rowcolor{resultpurple}
\ourmethod & \textbf{35.3} \\
\bottomrule
\end{tabular}
\end{table}

Grounding DINO \cite{liu2023groundingdino} is an object detector and phrase-grounding model rather than a semantic segmentation model. For a comparable experiment, we integrate the open-vocabulary classifiers and segmentation head while preserving the remaining training and evaluation settings. Table~\ref{tab:supp_grounding} reports the resulting A-150 comparison. Under this common segmentation setting, \ourmethod obtains 35.3 mIoU, compared with 33.2 mIoU for the Grounding DINO prior.

We additionally evaluate the generalized zero-shot setting in a unified label space. Unseen mIoU directly measures zero-shot ability, while seen and overall mIoU diagnose bias toward training categories and aggregate performance. The model reaches 45.5 seen mIoU, 26.8 unseen mIoU, and 35.2 overall mIoU, providing a direct measurement of transfer to unseen categories alongside aggregate performance.

\begin{figure*}[t]
    \centering
    \includegraphics[width=0.99\textwidth]{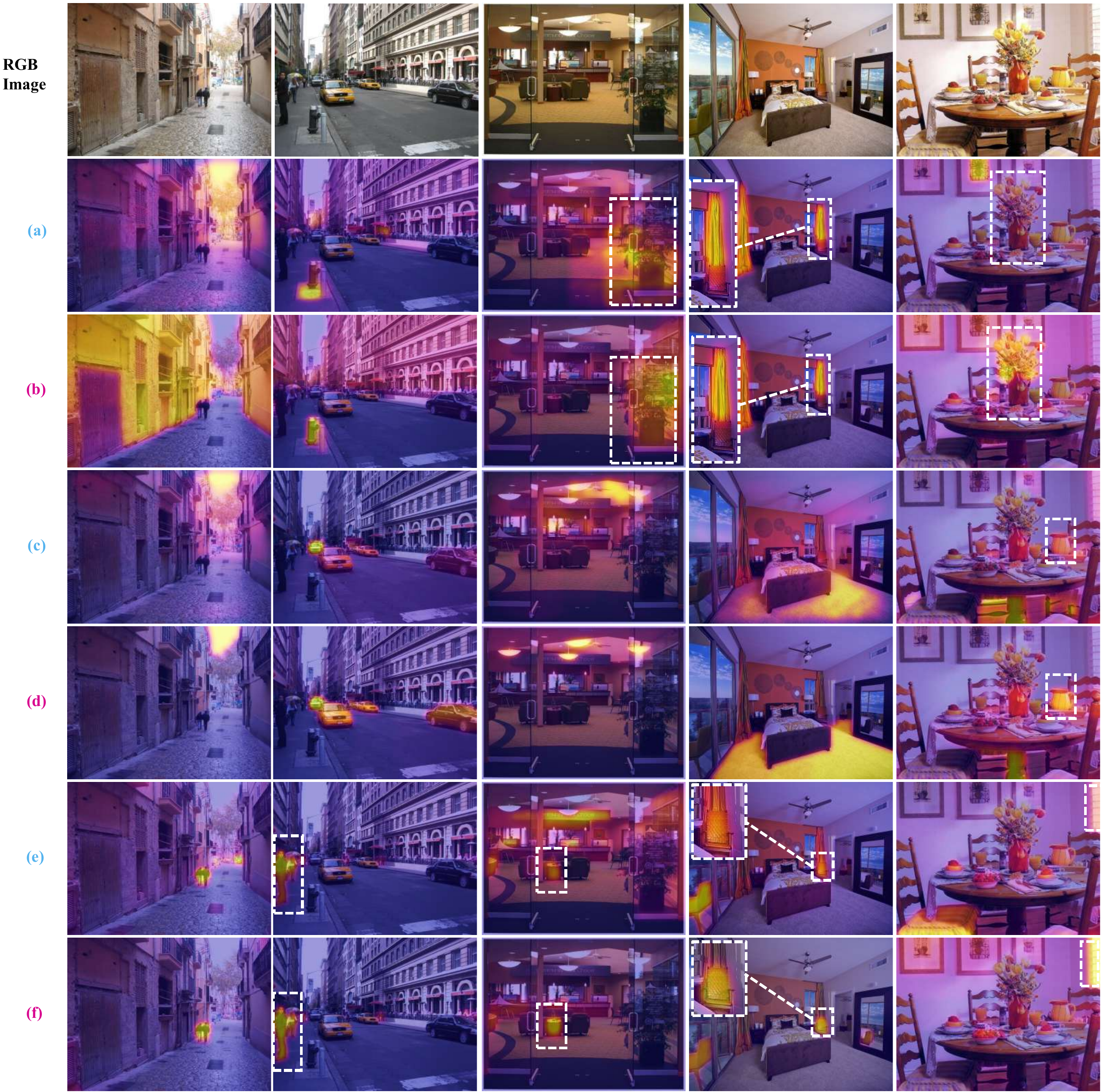}
    \caption{Additional qualitative comparisons of prediction probabilities in indoor and outdoor scenes. Baseline results are shown in cyan-labeled rows, while the corresponding \ourmethod results are shown in magenta-labeled rows. White dashed boxes highlight representative improvements.}
    \label{fig:supplemantery_cam}
\end{figure*}

\begin{figure*}[t]
    \centering
    \includegraphics[width=0.8\textwidth]{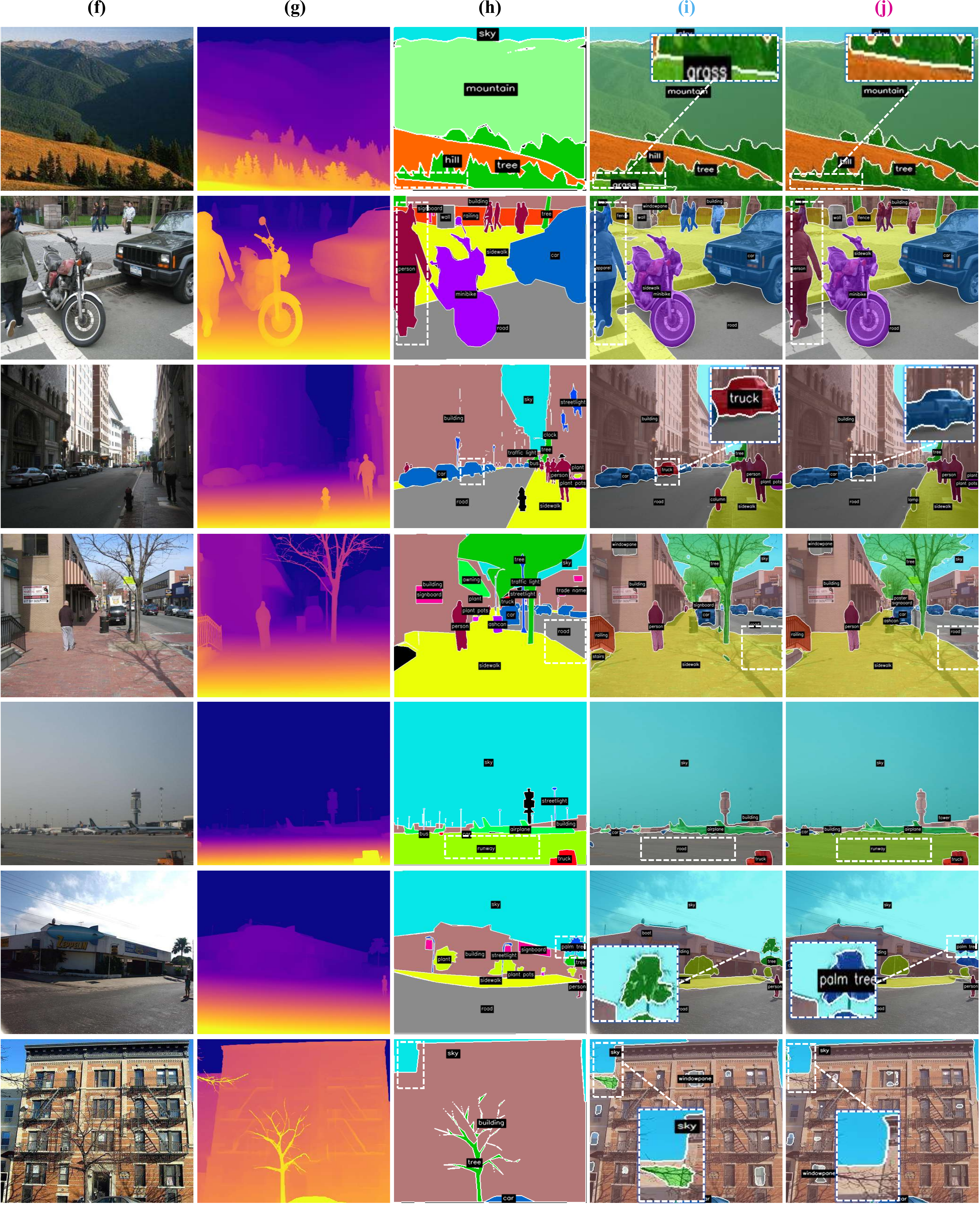}
    \centering
    \caption{Additional qualitative comparisons of semantic segmentation results in \textbf{outdoor scenarios}. (f), (g), and (h) denote the input RGB images, estimated depth maps, and ground-truth annotations, respectively. \textcolor{cyan}{(i)} shows the segmentation results produced by the baseline model. \textcolor{magenta}{(j)} displays the final predictions generated by our proposed \ourmethod. Challenging areas with significant improvements are highlighted with white dashed boxes for a clearer comparison.}
    \label{fig:supple_prediction_out}
\end{figure*}

\begin{figure*}[t]
    \centering
    \includegraphics[width=0.8\textwidth]{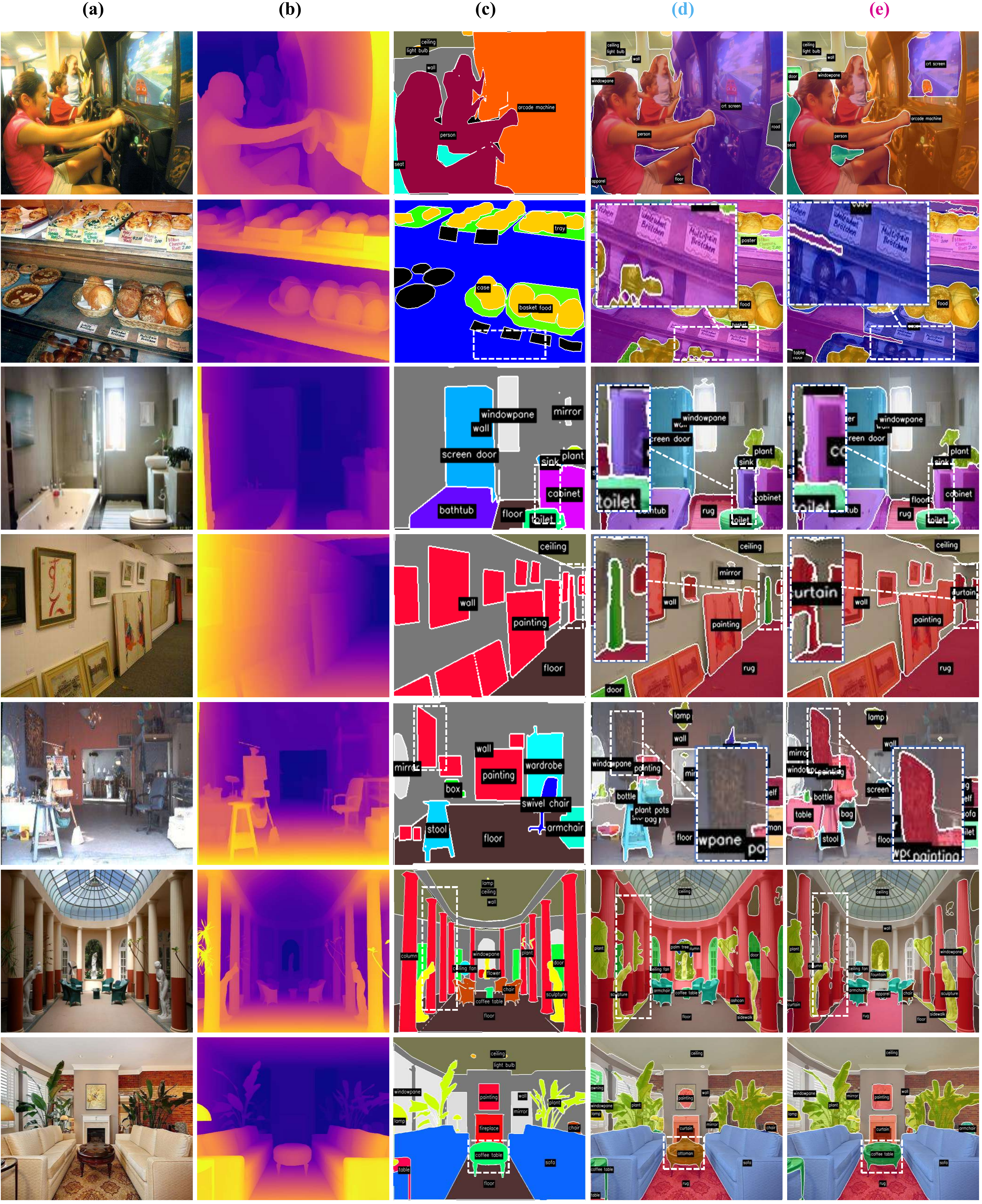}
    \centering
    \caption{Additional qualitative comparisons of semantic segmentation results in \textbf{indoor scenarios}. (a), (b), and (c) denote the input RGB images, estimated depth maps, and ground-truth annotations, respectively. \textcolor{cyan}{(d)} shows the segmentation results produced by the baseline model. \textcolor{magenta}{(e)} displays the final predictions generated by our proposed \ourmethod. Challenging areas with significant improvements are highlighted with white dashed boxes for a clearer comparison.}
    \label{fig:supple_prediction_in}
\end{figure*}

\subsection{Additional Qualitative Results on Prediction Probabilities}

To further validate the effectiveness of our proposed approach, we provide additional qualitative comparisons of prediction probabilities under diverse and cluttered scenarios. As shown in Fig.~\ref{fig:supplemantery_cam}, significantly improved areas are highlighted with white dashed boxes. It reveals that the baseline model frequently struggles with severe feature diffusion. Particularly in visually ambiguous regions, such as the distant objects in complex street views or the intricate boundaries of indoor furniture, the baseline's prediction probabilities in Figs.~\ref{fig:supplemantery_cam}\textcolor{cyan}{(a)}, \textcolor{cyan}{(c)}, and \textcolor{cyan}{(e)} are loosely distributed and often bleed into irrelevant backgrounds. This phenomenon reflects the inherent limitation of standard VLMs that lack explicit spatial constraints, leading to suboptimal cross-modal alignment.

In contrast, by effectively injecting global geometric priors, our \ourmethod produces significantly more confident and localized probability maps. As observed in Figs.~\ref{fig:supplemantery_cam}\textcolor{magenta}{(b)}, \textcolor{magenta}{(d)}, and \textcolor{magenta}{(f)}, the high-probability regions, indicated by warmer colors, are tightly anchored to the actual physical boundaries of the target objects. This demonstrates that our method effectively suppresses background noise and disambiguates spatial overlaps, thereby yielding highly discriminative semantic representations that are crucial for precise dense prediction tasks.

\subsection{Additional Qualitative Results of Semantic Segmentation}

To further validate the robustness and superior generalizability of our approach, we present extensive qualitative comparisons of semantic segmentation results across diverse and cluttered scenes. Indoor results are shown in Fig.~\ref{fig:supple_prediction_in}, and outdoor results are shown in Fig.~\ref{fig:supple_prediction_out}. As illustrated in Fig.~\ref{fig:supple_prediction_in}\textcolor{cyan}{(d)} and Fig.~\ref{fig:supple_prediction_out}\textcolor{cyan}{(i)}, the baseline model frequently struggles with visual ambiguities, such as objects with similar textures or severe spatial occlusions. Relying exclusively on 2D RGB cues, the baseline inevitably suffers from semantic diffusion, yielding over-segmented masks, hallucinated categories, and coarse object boundaries. In stark contrast, our proposed \ourmethod in Fig.~\ref{fig:supple_prediction_in}\textcolor{magenta}{(e)} and Fig.~\ref{fig:supple_prediction_out}\textcolor{magenta}{(j)} effectively overcomes these limitations by integrating explicit global geometric priors derived from the depth maps in Fig.~\ref{fig:supple_prediction_in}(b) and Fig.~\ref{fig:supple_prediction_out}(g). As highlighted by the white dashed boxes, our method successfully disambiguates complex spatial overlaps and delineates sharp, physical-aware boundaries. By anchoring scattered abstract semantics to concrete 3D layouts, \ourmethod produces highly precise segmentation masks that closely align with the Ground Truth in Fig.~\ref{fig:supple_prediction_in}(c) and Fig.~\ref{fig:supple_prediction_out}(h), further confirming its exceptional capability in dense open-vocabulary scene parsing.

\paragraph{\textbf{Are the geometric priors sensor-measured depth or complete 3D geometry}}
No. The official ADE20K, PASCAL-Context, PASCAL VOC, and COCO-Stuff settings used here do not provide synchronized sensor depth ground truth. We use monocular relative depth estimated from RGB images by Depth Anything V2 \cite{yang2024depth}. Its useful signals are relative boundaries, surface continuity, and foreground-background ordering rather than metric scale, sensed geometry, or a complete 3D reconstruction. Accordingly, ``depth-consistent physical support'' is the intended scope of the geometric prior. Estimated depth is a realistic and scalable setting for RGB-only OVS benchmarks, while evaluation with synchronized sensor depth remains a valuable direction for separating physical boundary alignment from monocular-estimation artifacts.

\paragraph{\textbf{Do the gains come only from additional foundation-model capacity}}
The controlled text-side and visual-side studies in Tables~\ref{tab:supp_text_control} and~\ref{tab:supp_visual_control} progressively introduce auxiliary RGB features and aligned depth while preserving the corresponding architecture. Auxiliary RGB features improve performance, but the best result in both controls requires aligned depth and geometric-consistency modeling. Thus, additional pretrained capacity contributes to the result but does not by itself explain the complete gain. Comparisons with appearance-based foundation features and mask adapters in Tables~\ref{tab:computational_efficiency} and~\ref{tab:inference_efficiency} further place this gain against contemporary alternatives with different capacity-efficiency trade-offs.

\paragraph{\textbf{When can depth be precomputed, and what is the cost for unseen online images}}
Depth can be generated once and cached when the image collection is known in advance, including training sets, fixed benchmarks, repeated evaluations, archival collections, and offline batch processing. This setting measures the segmentation core with RGB-D input already available. For a previously unseen image or a real-time stream, depth estimation is indispensable and must be included in end-to-end cost. Table~\ref{tab:supp_online_pipeline} therefore reports the complete online pipeline with Depth Anything V2 Small, Base, and Large, including depth latency, end-to-end latency, P95 latency, and peak memory. These end-to-end measurements are distinct from the synchronized $384\times384$ single-crop segmentation-core benchmark in Table~\ref{tab:inference_efficiency}; they should not be combined arithmetically.

\paragraph{\textbf{What does the CPMR centroid represent}}
CPMR does not compute a centroid from raw depth values, 3D coordinates, or complete object geometry, and it is not a simple mean of a learned response map. It projects the depth-conditioned high-level features produced by GCA$^2$ and the mask generator into a response map, computes the first moment of the response distribution inside each query mask, and applies Gaussian centripetal weights to suppress boundary and outlier responses. We therefore use the term \textit{feature-response centroid}. The resulting weighted contraction maps the query-specific spatial weights and visual features to the pooled query embedding, preserving the embedding dimension required by the open-vocabulary classifier.

\paragraph{\textbf{How are the affinity and log-bias bounds related}}
Under a fixed affinity floor of 0.05, the smallest attainable log affinity is $\log(0.05)$; consequently, an outer lower clamp below that value acts only as a numerical safeguard. The sensitivity experiment in Table~\ref{tab:B_ablation} instead uses coupled bounds: the affinity floor is $\exp(\log_{\text{min}})$ for each tested log-space lower bound. This clarification distinguishes the default stable formulation from the controlled bound sweep and prevents interpreting the outer clamp as independently active under a fixed 0.05 floor.

\paragraph{\textbf{What is the scope of the Grounding DINO and generalized zero-shot controls}}
Grounding DINO \cite{liu2023groundingdino} is a phrase-grounding detector rather than a semantic segmentation model. Table~\ref{tab:supp_grounding} is therefore a controlled auxiliary-prior comparison: we attach the same open-vocabulary classifiers and segmentation head and preserve the remaining training and evaluation protocol. It is not presented as a comparison with a native Grounding DINO segmentation system. Likewise, Table~\ref{tab:supp_gzsl} is a diagnostic of seen-category bias and unseen-category transfer in a unified label space, rather than a claim of comparability with GZSS methods that use different datasets or class partitions. We report it separately from the standard zero-shot benchmark tables and do not use it to support the principal state-of-the-art claim.

\paragraph{\textbf{Why can coplanar semantic boundaries remain difficult}}
When different materials, functions, or parts occupy the same geometric surface, a flat and confident depth prediction can still disagree with the semantic boundary. In that case, geometric continuity is not neutral: GCA$^2$ may preserve attention across the semantic transition, and CPMR may downweight peripheral fine-grained responses, producing an over-smoothing tendency. This mechanism is consistent with the part/material-group decrease and the limited PC-459 gain. A suitable future remedy is cross-modal boundary-discordance detection, which identifies strong RGB or semantic gradients coinciding with weak depth gradients, rather than relying only on depth uncertainty.

\section{Broader Applications and Future Directions}
Our framework improves the spatial localization of open-vocabulary semantics in cluttered and occluded scenes, which can support open-world perception in autonomous systems, robotic navigation, assistive perception, and large-scale scene analysis. Because \ourmethod uses estimated relative depth rather than specialized sensing hardware, it can be applied to existing RGB image collections and deployed with different monocular depth estimators according to the available latency and memory budget. At the same time, safety-critical use requires explicit treatment of unreliable geometry, especially under extreme lighting, reflective or transparent surfaces, small distant objects, and coplanar fine-grained categories. Future work will investigate cross-modal boundary-discordance detection, adaptive geometric weighting, temporally consistent calibration for video, and evaluation on RGB-D benchmarks with synchronized sensor depth.

\begin{table}[t]
\centering
\caption{Generalized zero-shot evaluation.}
\label{tab:supp_gzsl}
\setlength{\tabcolsep}{40pt}
\begin{tabular}{lc}
\toprule
\rowcolor[HTML]{F2F2F2}
Metric & Result \\
\midrule
Seen mIoU & 45.5 \\
Unseen mIoU & 26.8 \\
\rowcolor{resultpurple}
Overall mIoU & 35.2 \\
\bottomrule
\end{tabular}
\end{table}

\section{Additional Clarifications}
\label{sec:supp_clarifications}

The failure cases do not imply that predictions are determined entirely by depth. The G$^2$TEC gate retains static CLIP text embeddings, and the visual pathway preserves RGB/VLM semantics. For uncertain or false depth boundaries, future work can use reliability-aware weighting to weaken GCA$^2$ bias and CPMR weighting. Coplanar transitions require a different signal: cross-modal boundary-discordance detection can identify strong RGB or semantic gradients that coincide with weak depth gradients and prevent continuous geometry from suppressing useful semantic distinctions.

\vfill

\end{document}